\documentclass[10pt,twocolumn,letterpaper]{article}

\usepackage{cvpr}              
\usepackage{booktabs}
\usepackage{graphicx}
\usepackage{float}
\usepackage{booktabs}
\usepackage{graphicx}
\usepackage{placeins}

\usepackage{cuted}
\usepackage{caption}
\usepackage{amsthm}
\newtheorem{theorem}{Theorem}
\usepackage{algorithm}
\usepackage{algpseudocode}
\usepackage{xcolor}

\usepackage[table]{xcolor}

\definecolor{nfRed}{RGB}{180,32,38}

\providecommand{\NFChange}[1]{\textcolor{nfRed}{#1}}

\algdef{SE}[NF]{NFIf}{NFEndIf}[1]
  {\textcolor{nfRed}{\algorithmicif\ #1\ \algorithmicthen}}
  {\textcolor{nfRed}{\algorithmicend\ \algorithmicif}}
\definecolor{cvprblue}{rgb}{0.21,0.49,0.74}
\usepackage[pagebackref,breaklinks,colorlinks,allcolors=cvprblue]{hyperref}

\def\confName{CVPR}
\def\confYear{2027}

\title{Noise Forcing: Noise-Aware Teacher Supervision for Few-Step Visual Generation}

\author{
Yijing Cui$^{1,*}$ \enspace
Conglang Zhang$^{2,*}$ \enspace
Zihao Yang$^{4}$ \enspace
Zhanpeng Ouyang$^{3,\ddagger}$ \enspace
Zhiyu Shen$^{5}$ \enspace
Kaicheng Zhang$^{6}$ \\
Yanqi Bao$^{3}$ \enspace
Weiqiang Ren$^{3}$ \enspace
Qian Zhang$^{3}$ \enspace
Zhen Dong$^{2}$ \enspace
Zhengqing Chen$^{3,\dagger}$ \enspace
Bin Wang$^{1,\dagger}$ \\[4pt]
{\small
$^{1}$Tsinghua University \quad
$^{2}$Wuhan University \quad
$^{3}$Horizon Robotics
}\\
{\small
$^{4}$University of Science and Technology of China \quad
$^{5}$Harbin Institute of Technology \quad
$^{6}$Anyverse
}\\[3pt]
{\small
$^{*}$Equal contribution \quad
$^{\ddagger}$Project leader \quad
$^{\dagger}$Corresponding authors
}\\[5pt]
{\small\ttfamily
Project page: \url{https://yijingcui0611.github.io/noise-forcing/}
}\\[2pt]
{\small\ttfamily
\href{mailto:cuiyj25@mails.tsinghua.edu.cn}
{cuiyj25@mails.tsinghua.edu.cn}
\quad
\href{mailto:ConglangZhang@whu.edu.cn}
{ConglangZhang@whu.edu.cn}
}
}

\begin{document}
\maketitle

\begin{strip}
    \vspace*{-1.0cm}    
    \centering
    \includegraphics[width=\textwidth]{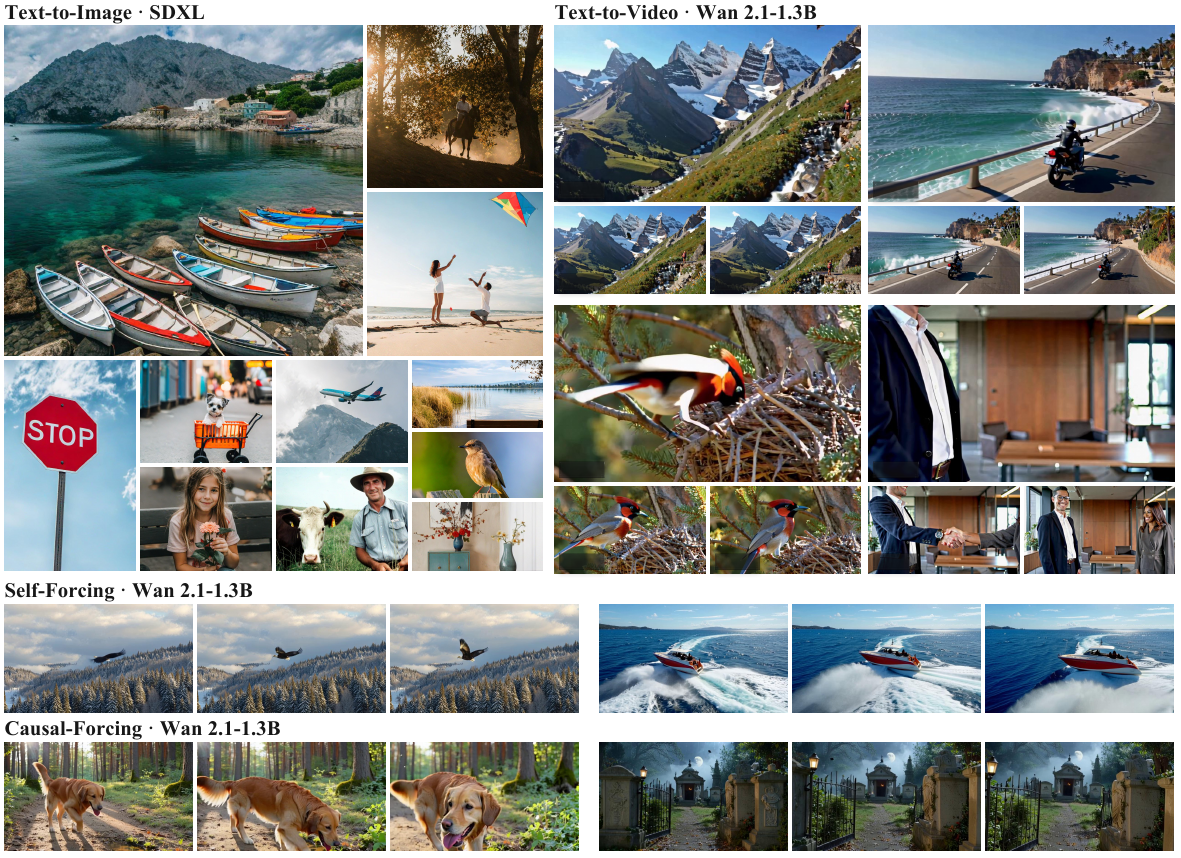}
    \captionsetup{hypcap=false}
    \captionof{figure}{
        Qualitative examples generated by Noise Forcing
        across image and video generation tasks.
    }
    \label{fig:teaser}
    \captionsetup{hypcap=true}
\end{strip}



\begin{abstract}
Distribution Matching Distillation (DMD) enables efficient
few-step visual generation by aligning student and target
distributions. However, DMD suffers from a distribution
mismatch between student-generated noisy states and the
teacher's target noisy-state distribution. To address
these issues, we first analyze the impact of distribution
mismatch on DMD supervision and establish an upper bound
on teacher prediction error that increases with the KL
divergence between target and student noisy-state
distributions. Motivated by this analysis, we propose
Noise Forcing, a unified distillation framework that
exploits the noise process for both teacher correction
and supervision regulation. Specifically, Noise-Cycle
Correction (NCC) performs local re-noising followed by
teacher-guided recovery to reduce distribution mismatch
while returning the teacher input to its original noise
level. High-Noise Gating (HNG) selectively activates
corrected DMD supervision in high-noise regions using
an offline-calibrated threshold, while retaining
adversarial supervision throughout the noise range.
Extensive experiments on text-to-image and text-to-video
generation demonstrate the effectiveness of Noise
Forcing, achieving an FID of 15.83 (17.7\% lower than
DMD2) and a VBench total score of 85.25, with further
improvements across different distillation frameworks.
\end{abstract}
    
\section{Introduction}
\label{sec:introduction}

Diffusion and flow matching models have achieved remarkable progress in image and video generation, but their iterative sampling procedures incur substantial inference costs and latency. Few-step distillation addresses this limitation by transferring the generative capabilities of pretrained multi-step models into student generators that require only a few sampling steps.

Distribution Matching Distillation (DMD)~\citep{yin2024onestep} is a representative framework for few-step generation. It aligns the student and target distributions through the prediction difference between a frozen teacher (real-score) model and an online fake-score model. Subsequent works improve this framework through adversarial supervision~\citep{sauer2023add,yin2024improved}, refined matching objectives and guidance mechanisms~\citep{xu2025fdistill,liu2026decoupleddmd}, and diversity-oriented training strategies~\citep{wu2026dpdmd,zheng2026rcm}. 
Despite these advances, distilled students may still exhibit artifacts such as color oversaturation and texture distortions~\citep{chen2026dfd,zhao2026maskforcing}. This raises a fundamental question: \textit{does a teacher's high-quality generative capability necessarily translate into reliable and consistently beneficial supervision for student-generated states?}

We attribute unreliable DMD supervision to the distribution mismatch between noisy states induced by the target and student distributions. The teacher is trained to denoise noisy samples drawn from the target distribution, whereas DMD requires it to guide noisy states derived from student outputs. Our analysis shows that this mismatch can amplify teacher prediction errors, with the corresponding error upper bound increasing with the KL divergence between the two noisy-state distributions. We further show that re-noising followed by teacher-guided recovery can reduce this mismatch while returning the input to its original noise level, providing a principled basis for more reliable teacher supervision.



Building on these analysis, we propose \textbf{Noise Forcing}, a framework for reliable and noise-aware teacher supervision. \textbf{High-Noise Gating (HNG)} selectively applies corrected DMD supervision above a fixed noise threshold, while retaining adversarial supervision throughout the noise range. Within these regions, \textbf{Noise-Cycle Correction (NCC)} refines teacher queries through repeated local re-noising followed by teacher-guided recovery to the original noise level. This cycle aims to carry the mismatch reduction induced by additional noise back to the original evaluation level. We keep the correction local to limit content drift and evaluate the fake-score model at the original student-induced state, preserving the reference against which the corrected teacher prediction guides the student. Together, HNG selects where teacher supervision is applied, while NCC improves how it is constructed, allowing teacher guidance and adversarial supervision to play complementary roles.

We evaluate Noise Forcing across image and video generation and multiple distillation settings. On text-to-image generation, our method achieves an FID of 15.83, a 17.7\% reduction over DMD2, while improving text alignment and sample diversity. On text-to-video generation, it achieves a VBench total score of 85.25, with higher quality and semantic scores than DMD2. Under both Self-Forcing and Causal-Forcing, Noise Forcing improves quality, semantic, and overall scores over the corresponding baselines. Ablation studies examine the effects of teacher correction and low-noise adversarial supervision, revealing their trade-offs among quality, semantic alignment, and diversity.

Our main contributions are summarized as follows:
\begin{itemize}
    \item We analyze teacher supervision under student--target query mismatch, relating a teacher-prediction error bound to distributional KL divergence and establishing noise-induced KL contraction as a common basis for query refinement and supervision selection.

    \item We propose Noise Forcing, combining High-Noise Gating and Noise-Cycle Correction to improve how and where teacher supervision is applied, while limiting content drift and preserving the original student-distribution.

    \item We demonstrate improvements in generation quality and text alignment over DMD2 on image and video generation, together with gains in quality, semantic, and overall scores under Self-Forcing and Causal-Forcing.
\end{itemize}

\section{Related Work}
\label{sec:related_work}

\subsection{Trajectory-Based Diffusion Distillation}

Trajectory-based distillation accelerates sampling by learning teacher-induced denoising mappings. Early direct distillation learns a teacher sampler's endpoint \citep{luhman2021knowledge}, while Progressive Distillation recursively compresses two teacher updates into one \citep{salimans2022progressive}. InstaFlow facilitates one-step distillation by straightening trajectories through reflow \citep{liu2024instaflow}. Consistency Models enforce shared endpoint predictions along probability-flow ODE trajectories \citep{song2023consistency}. Subsequent advances improve consistency training \citep{song2024improvedconsistency}, extend it to guided latent diffusion \citep{luo2023latent}, and learn multistep or arbitrary-time trajectory mappings \citep{heek2024multistep,kim2024consistency}. sCM stabilizes and scales continuous-time consistency training \citep{lu2025scm}, while rCM adds score-distillation regularization to address the detail and temporal-fidelity limitations of pure sCM distillation \citep{zheng2026rcm}.

\subsection{Distribution-Matching Diffusion Distillation}

Distribution-matching methods align generated and target distributions rather than individual teacher trajectories. Adversarial approaches use discriminator-based supervision \citep{sauer2023add,sauer2024ladd,lin2024sdxllightning}, while Diff-Instruct and SwiftBrush develop score-based distillation \citep{luo2023diffinstruct,nguyen2024swiftbrush}. SwiftBrush v2 improves initialization and image--text alignment \citep{dao2024swiftbrushv2}. DMD uses a frozen teacher and an online fake-score model to approximate reverse-KL gradients at noisy student states \citep{yin2024onestep}. DMD2 removes paired regression and combines two-time-scale updates with real-data GAN supervision \citep{yin2024improved}. Flash Diffusion likewise combines regression, score-based matching, and adversarial training \citep{chadebec2025flash}.

Subsequent work revisits the matching objective and guidance mechanism. SiD develops score-identity-based objectives \citep{zhou2024sid}, while $f$-distill extends distribution matching to general $f$-divergences \citep{xu2025fdistill}. DMAD uses classifier-based density-ratio estimation in place of auxiliary score fitting \citep{yu2026dmad}. Decoupled DMD separates CFG augmentation from distribution matching and designs their re-noising schedules independently \citep{liu2026decoupleddmd}.

Other extensions modify training stages or supervisory context. DP-DMD separates first-step teacher-target supervision from later DMD refinement and blocks the latter's gradients at the first-step output \citep{wu2026dpdmd}, while DUET relays an independently trained high-noise sCM expert to a low-noise DMD expert \citep{li2026duet}. DistillAlign combines teacher-aligned initialization with consistency-constrained DMD \citep{li2026distillalign}, and CoDMD adds batch- and frame-level relational supervision \citep{zhang2026codmd}. For autoregressive video distillation, Self Forcing trains on self-generated contexts to reduce exposure bias \citep{huang2025selfforcing}, whereas Causal Forcing uses an autoregressive teacher for ODE initialization to address architectural mismatch \citep{zhu2026causal}. Mask Forcing further modifies student rollouts by mixing scheduled-noise and cleaner tokens \citep{zhao2026maskforcing}.

Teacher-query construction and noise-dependent supervision are more directly related to our focus. DisBack mitigates unreliable teacher scores through an intermediate-teacher curriculum \citep{zhang2025distribution}, and Phased DMD constructs phase-specific intermediate-distribution objectives with subinterval-correct score supervision \citep{fan2026phaseddmd}. DFD introduces reference-video guidance into the real-teacher branch while retaining student-generated queries for the fake model \citep{chen2026dfd}. EASD coordinates score and adversarial supervision by biasing their timestep sampling toward high- and low-noise regions, respectively \citep{peng2026easd}.

Noise Forcing focuses on the reliability of queries made to a fixed teacher on student-generated states. It refines teacher queries through local re-noising and teacher-guided recovery to the original supervision timestep, while keeping the fake-score query unchanged and limiting content drift. High-noise gating selectively applies the corrected DMD supervision, while GAN supervision remains active throughout the noise range.

\section{Noise Forcing for Reliable Supervision}
\label{sec:noise_forcing}
\label{sec:method}

\begin{figure*}[t]
    \centering
    \includegraphics[width=0.8\textwidth]{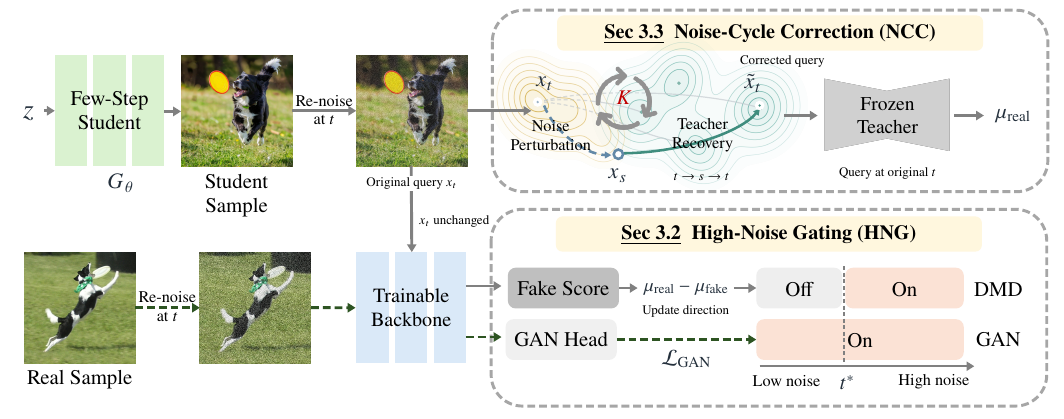}
    \caption{
    Training pipeline of Noise Forcing.
    The few-step student is optimized through distribution matching and adversarial training.
    (a) Noise-Cycle Correction refines teacher queries through repeated stochastic perturbations and deterministic teacher updates.
    (b) High-Noise Gating applies corrected DMD supervision at higher noise levels, while retaining adversarial training across all noise levels.
    }
    \label{fig:pipeline}
\end{figure*}

Noise Forcing aims to improve the reliability of DMD supervision by reducing student--target distribution mismatch while keeping teacher guidance relevant to the original student samples. It combines High-Noise Gating (HNG), which selects the noise regions in which DMD supervision is applied, with Noise-Cycle Correction (NCC), which locally refines teacher inputs within those regions. Adversarial training is retained throughout. Figure~\ref{fig:pipeline} presents an overview of the framework.

\subsection{Preliminaries}
\label{sec:preliminaries}

\paragraph{Flow matching.}
We omit conditioning for clarity. Given a clean sample $x$, the rectified-flow path is
\begin{equation}
    x_t=(1-t)x+t\epsilon,
    \qquad
    \epsilon\sim\mathcal{N}(0,I).
    \label{eq:forward}
\end{equation}
Here, larger $t$ corresponds to more noise. The velocity model $v(x_t,t)$ is trained by squared-error regression to $\epsilon-x$. We denote its clean prediction by $\mu(x_t,t)=x_t-t\,v(x_t,t)$.

\paragraph{Distribution matching distillation.}
Let $x=G_\theta(z)$, with $z\sim\mathcal{N}(0,I)$, denote the student output. We write $q_t$ and $p_t$ for the noised student and target distributions, respectively. DMD matches these distributions using reverse KL divergence. Following DMD2, we use $\mu_{\mathrm{real}}$ for the frozen teacher and $\mu_{\mathrm{fake}}$ for the model fitted to student samples. Suppressing scalar weighting and normalization, the generator gradient is expressed as
\begin{equation}
\begin{aligned}
    \nabla_\theta\mathcal{L}_{\mathrm{DMD}}
    \simeq -\mathbb{E}\Bigg[
    &\left(\frac{\partial G_\theta(z)}{\partial\theta}\right)^{\!\top}\\[-2pt]
    &\big(\mu_{\mathrm{real}}(x_t,t)
    -\mu_{\mathrm{fake}}(x_t,t)\big)
    \Bigg].
\end{aligned}
    \label{eq:dmd}
\end{equation}
The real-minus-fake difference gives the unnormalized descent direction in output space. Both predictions are detached during the generator update. The fake model is trained by flow matching on generated samples. Teacher-dependent normalization is retained in implementation.

\subsection{High-Noise Gating (HNG)}
\label{sec:noise_gating}

HNG determines the noise regions in which teacher supervision is applied. We motivate this selection by relating teacher prediction error to distribution mismatch and examining how noise reduces this mismatch.

\subsubsection{Analysis}
\label{sec:gating_theory}

\paragraph{Teacher prediction under distribution mismatch.}
\label{sec:query_mismatch}
With the fake prediction fixed, teacher prediction error enters the real-minus-fake direction directly. Let $\mu^\star$ denote the ideal clean predictor for the target distribution, and define
\begin{equation}
    \ell_t(u)=
    \big\|\mu_{\mathrm{real}}(u,t)-\mu^\star(u,t)\big\|^2.
    \label{eq:teacher_error}
\end{equation}
For a fixed $0<t<1$, assuming $0\leq\ell_t(u)\leq M_t$, the bounded-expectation inequality and Pinsker's inequality give
\begin{equation}
\mathbb{E}_{q_t}[\ell_t]
\leq {}\mathbb{E}_{p_t}[\ell_t]+M_t\sqrt{\frac{1}{2}
D_{\mathrm{KL}}(q_t\|p_t)}.
\label{eq:teacher_error_bound}
\end{equation}
The first term measures teacher error on the target distribution; the second bounds the additional risk due to query mismatch. Thus, even a well-trained teacher may provide unreliable supervision when queried on a different student distribution. Reducing this mismatch can tighten the teacher-error bound. Although this mismatch may decrease as the student converges, it can still compromise the supervision guiding that convergence, motivating its mitigation during training. The analysis concerns the teacher contribution before normalization; fake-model error also affects the complete DMD update.

\paragraph{Noise-induced KL contraction.}
\label{sec:noise_contraction}

To reduce the mismatch term in Eq.~\eqref{eq:teacher_error_bound}, we exploit KL contraction under a shared noising channel. The following result provides a common basis for refining teacher queries and selecting supervision noise levels.

\begin{theorem}[KL contraction under increasing noise]
\label{thm:noise_contraction}
Let $q_t$ and $p_t$ be the RF marginals of the student and target distributions. For any $0<t<s<1$,
\begin{equation}
    D_{\mathrm{KL}}(q_s\|p_s)
    \leq D_{\mathrm{KL}}(q_t\|p_t).
    \label{eq:noise_contraction}
\end{equation}
\end{theorem}

\begin{proof}
Set $a=(1-s)/(1-t)$ and construct the transition
\begin{equation}
    y=a u+\sqrt{s^2-a^2t^2}\,\xi,
    \qquad \xi\sim\mathcal{N}(0,I),
    \label{eq:proof_noising}
\end{equation}
with $\xi$ independent of $u$. If $u=(1-t)x+t\epsilon$, then $a(1-t)=1-s$ and the combined noise variance is $a^2t^2+(s^2-a^2t^2)=s^2$. Thus $y$ has the RF marginal at $s$ for either clean distribution. Writing the shared transition density as $k(y\mid u)$ gives $q_s(y)=\int q_t(u)k(y\mid u)\,du$, and likewise for $p_s$. The integral log-sum inequality yields
\begin{equation}
\begin{aligned}
    &D_{\mathrm{KL}}(q_s\|p_s)\\
    &\quad\leq\iint q_t(u)k(y\mid u)
        \log\frac{q_t(u)}{p_t(u)}\,du\,dy\\
    &\quad=D_{\mathrm{KL}}(q_t\|p_t),
\end{aligned}
    \label{eq:proof_kl_contraction}
\end{equation}
where the final equality uses $\int k(y\mid u)\,dy=1$.
\end{proof}

Equation~\eqref{eq:noise_contraction} motivates restricting DMD to higher-noise regions, where student and target distributions are less mismatched, while retaining real-data adversarial supervision throughout. The guarantee concerns KL; the target-distribution error and $M_t$ in Eq.~\eqref{eq:teacher_error_bound} can also vary with noise level.

\subsubsection{Method}

We increase the adversarial weight $\lambda_{\mathrm{GAN}}$ and disable DMD when the renoising level falls below a fixed threshold $t^*$. With $m(t)=\mathbf{1}\{t\geq t^*\}$, low-noise updates use only GAN supervision; higher-noise updates combine GAN with NCC-based DMD, introduced in Sec.~\ref{sec:teacher_correction}. The renoising procedure, timestep sampling, and fake-model training are unchanged.

\subsection{Noise-Cycle Correction (NCC)}
\label{sec:teacher_correction}

High-noise selection reduces distribution mismatch but need not eliminate it. NCC further refines teacher queries at the selected noise level while keeping the resulting guidance relevant to the original student samples.

\subsubsection{Analysis}
\label{sec:teacher_theory}

\paragraph{Teacher-guided transport.}

For NCC, we seek to exploit this contraction while keeping the teacher evaluation at the original noise level $t$. We therefore refine teacher queries through a local noise excursion followed by teacher-guided transport back to $t$.

Consider one correction round with fixed $s>t$. Let $F$ be an idealized teacher flow that is invertible and transports $p_s$ to $p_t$, and let $\tilde q_t$ be the distribution obtained by applying $F$ to $q_s$. Combining KL invariance under a common invertible transformation with Eq.~\eqref{eq:noise_contraction} gives
\begin{equation}
\begin{aligned}
    D_{\mathrm{KL}}(\tilde q_t\|p_t)
    &=D_{\mathrm{KL}}(q_s\|p_s)\\
    &\leq D_{\mathrm{KL}}(q_t\|p_t).
\end{aligned}
    \label{eq:transport_contraction}
\end{equation}
Additional noising contracts the mismatch, and teacher transport carries this reduction back to the original evaluation time. Since the target-distribution error and $M_t$ are unchanged at fixed $t$, the complete cycle tightens or preserves the bound in Eq.~\eqref{eq:teacher_error_bound}. The practical correction approximates this ideal transport; learned velocities, Euler discretization, and any additional guidance can introduce deviations.

The contraction above controls the teacher-error bound at the corrected query. Using this prediction in DMD additionally requires preserving its correspondence to the original sample and the student-distribution reference.

\paragraph{Content correspondence.}
The prediction error relative to the ideal target at the original $x_t$ decomposes as
\begin{equation}
\begin{aligned}
    &\mu_{\mathrm{real}}(\tilde x_t,t)-\mu^\star(x_t,t)\\
    &\quad=\big[\mu_{\mathrm{real}}(\tilde x_t,t)
        -\mu^\star(\tilde x_t,t)\big]\\
    &\qquad+\big[\mu^\star(\tilde x_t,t)
        -\mu^\star(x_t,t)\big].
\end{aligned}
    \label{eq:content_correspondence}
\end{equation}
Equation~\eqref{eq:teacher_error_bound}, applied to $\tilde q_t$, bounds the mean squared magnitude of the first term. The second term measures the change in the ideal clean target, which is not controlled by marginal KL. Excessive correction may therefore provide a more accurate prediction for different content. Keeping correction local aims to limit this mismatch.

\paragraph{Preserving the student reference.}
With $\mu_{\mathrm{fake}}(x_t,t)$ unchanged, Eq.~\eqref{eq:content_correspondence} also gives the error in the DMD direction relative to ideal teacher supervision at $x_t$. Querying the fake model at $\tilde x_t$ instead introduces an additional term, $\mu_{\mathrm{fake}}(x_t,t)-\mu_{\mathrm{fake}}(\tilde x_t,t)$, which is not controlled by the teacher-error bound. The model still estimates $q_t$; changing its query does not make it estimate $\tilde q_t$. We therefore retain the original fake query and training procedure.

\subsubsection{Method}

We construct a corrected teacher query by alternating a stochastic perturbation and a deterministic teacher update. Given $x_t$, we sample $s=t+\delta$, with $\delta\sim\mathcal{U}[\delta_{\min},\delta_{\max}]$, and clip $s$ below $1$. Using the RF coefficients in Eq.~\eqref{eq:forward}, we perturb the query as
\begin{equation}
\begin{aligned}
    x_s&=a x_t+\sqrt{s^2-a^2t^2}\,\xi,\\
    a&=\frac{1-s}{1-t},
    \qquad \xi\sim\mathcal{N}(0,I).
\end{aligned}
    \label{eq:correction_forward}
\end{equation}
For inputs following Eq.~\eqref{eq:forward}, this auxiliary transition matches the RF conditional mean and variance at $s$. We then take one deterministic Euler step with the teacher velocity to return to $t$, defining
\begin{equation}
    C(x_t,t)=x_s-(s-t)v_{\mathrm{real}}(x_s,s).
    \label{eq:correction}
\end{equation}
Here, $v_{\mathrm{real}}$ is the velocity underlying $\mu_{\mathrm{real}}$. Applying $C$ repeatedly gives $\tilde x_t=C^K(x_t,t)$; each round samples a fresh time increment and Gaussian noise, and returns to the same original time $t$.

We evaluate the teacher at $\tilde x_t$ and substitute its prediction into Eq.~\eqref{eq:dmd}, giving the surrogate generator gradient
\begin{equation}
\begin{aligned}
    \nabla_\theta\mathcal{L}_{\mathrm{NCC}}
    \simeq -\mathbb{E}\Bigg[
    &\left(\frac{\partial G_\theta(z)}{\partial\theta}\right)^{\!\top}\\[-2pt]
    &\big(\mu_{\mathrm{real}}(\tilde x_t,t)
    -\mu_{\mathrm{fake}}(x_t,t)\big)
    \Bigg].
\end{aligned}
    \label{eq:corrected_dmd}
\end{equation}
The final teacher evaluation is performed after the last correction round, while the fake model is evaluated at the original $x_t$. All correction steps and model predictions are detached; generator gradients flow only through the original output $x$. The teacher-dependent normalization is retained using the corrected teacher prediction.

\subsection{Joint training objective.}
Combining the gate in Sec.~\ref{sec:noise_gating} with the corrected DMD update above, the generator objective is
\begin{equation}
\begin{aligned}
    \mathcal{L}_G
    ={}&\lambda_{\mathrm{GAN}}\mathcal{L}_{\mathrm{GAN}}\\
    &+\lambda_{\mathrm{DMD}}\mathbb{E}_t\!\left[
    m(t)\mathcal{L}_{\mathrm{NCC}}(t)\right],
\end{aligned}
    \label{eq:noise_gating_loss}
\end{equation}
where $\mathcal{L}_{\mathrm{NCC}}(t)$ denotes the surrogate loss implementing Eq.~\eqref{eq:corrected_dmd} at time $t$.

Together, HNG and NCC determine where teacher supervision is applied and how it is constructed: each retained DMD update uses a locally corrected teacher prediction, while adversarial learning provides real-data feedback across all noise levels.

\section{Experiments}
\label{sec:experiments}


\subsection{Experimental Setup}
\label{sec:exp_setup}


\paragraph{Datasets and Models.}
We evaluate the effectiveness and generalizability
of Noise Forcing on both text-to-image and
text-to-video synthesis across different
distillation settings and model architectures.
For text-to-image generation, following
DMD2~\cite{yin2024improved}, we distill
SDXL~\cite{podell2023sdxl} into a four-step
generator using 500K real images from
LAION-Aesthetics and their corresponding
teacher-generated samples.
We evaluate the resulting model on the
zero-shot COCO 2014 benchmark to assess
generation quality and text-image alignment.
For text-to-video synthesis, we distill
Wan2.1-T2V-1.3B into a four-step generator
using the ViPE dataset, evaluating its
generation quality and temporal consistency.
To further investigate the applicability
of our method to different distillation
frameworks and model scales, we conduct
additional experiments under Self-Forcing
and Causal-Forcing settings, where a
Wan2.1-14B teacher is distilled into a
Wan2.1-1.3B student using the UltraVideo
dataset. These settings allow us to evaluate
Noise Forcing across image and video
generation tasks with different teacher-student
configurations.


\paragraph{Implementation Details.}
We apply Noise-Cycle Correction (NCC) with
$K=4$ correction steps across all experiments,
where each step performs local re-noising followed
by teacher-guided recovery to the original noise level.
For High-Noise Gating (HNG), we selectively activate
corrected DMD supervision in high-noise regions,
while retaining adversarial supervision across
the entire noise range. In low-noise regions,
the generator is optimized using adversarial
supervision alone. The gating thresholds and
additional training configurations are provided
in the appendix.

\paragraph{Evaluation Metrics.}
We adopt a unified evaluation protocol with
identical initial noise across compared methods
to ensure fair comparisons.
For text-to-image generation, we report
FID and PatchFID to assess visual fidelity,
and CLIP Score and ImageReward to evaluate
text-image alignment and perceptual quality.
For text-to-video generation, both
Self-Forcing and Causal-Forcing are evaluated
using the official VBench evaluation protocol,
reporting quality, semantic, and total scores.
Additional training and evaluation details,
along with more qualitative comparisons,
are provided in the appendix.


\subsection{Comparisons}
\label{sec:quantitative}

\begin{figure}[H]
\centering
\includegraphics[width=\columnwidth]{
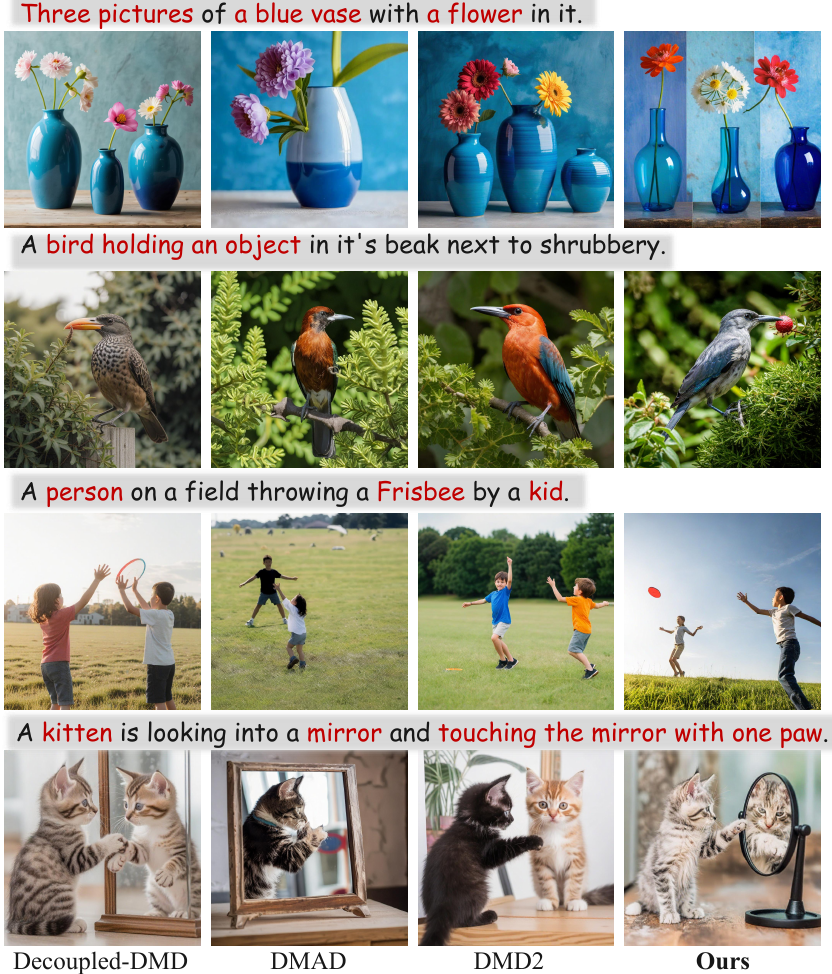}
\caption{
Qualitative comparisons of our method and
baseline models for text-to-image generation.
Columns show Decoupled DMD, DMAD, DMD2,
and ours, in that order.
All compared images are generated using
identical initial noise and text prompts.
Red text highlights key semantic attributes
in each prompt.
}
\label{fig:t2i_qualitative}
\end{figure}

\paragraph{Text-to-Image Synthesis.}
Our four-step generator achieves an FID
of 15.83 and a PatchFID of 20.57
(Table~\ref{tab:t2i_main}),
outperforming DMD2~\cite{yin2024improved}
(19.24/20.84) on both metrics.
Furthermore, our method improves CLIP-S
from 33.16 to 33.71, demonstrating
improved text-image alignment.
Qualitative comparisons are shown in
Fig.~\ref{fig:t2i_qualitative}. Our method better captures the intended semantics (for example, the vase layout, the bird holding an object,
the frisbee action, and the kitten's reflection).

\begin{table}[t]
\centering
\caption{
Quantitative comparison of text-to-image generation methods.
The best results are highlighted in bold, and the
second-best results are underlined.
}
\label{tab:t2i_main}
\small
\setlength{\tabcolsep}{3pt}
\renewcommand{\arraystretch}{1.1}
\resizebox{\columnwidth}{!}{
\begin{tabular}{lcccc}
\toprule
Method
& FID $\downarrow$
& PatchFID $\downarrow$
& CLIP-S $\uparrow$
& ImageReward $\uparrow$ \\
\midrule

Lightning~\cite{lin2024sdxllightning}
& 24.4844 & 24.4354
& 33.1484 & 0.7301 \\

Flash~\cite{chadebec2025flash}
& 22.9477 & 32.1583
& 31.8349 & 0.1843 \\

Decoupled DMD~\cite{liu2026decoupleddmd}
& 22.2503 & 23.4834
& \underline{33.4903}
& \textbf{0.9725} \\

DMAD~\cite{yu2026dmad}
& \textbf{14.4775}
& \textbf{19.8427}
& 32.7947 & 0.3798 \\

DMD2~\cite{yin2024improved}
& 19.2410 & 20.8400
& 33.1576 & 0.7826 \\

\midrule

\textbf{Ours}
& \underline{15.8324}
& \underline{20.5708}
& \textbf{33.7094}
& \underline{0.7852} \\

\bottomrule
\end{tabular}
}
\end{table}

\begin{figure*}[!t]
\centering
\includegraphics[width=\textwidth]{
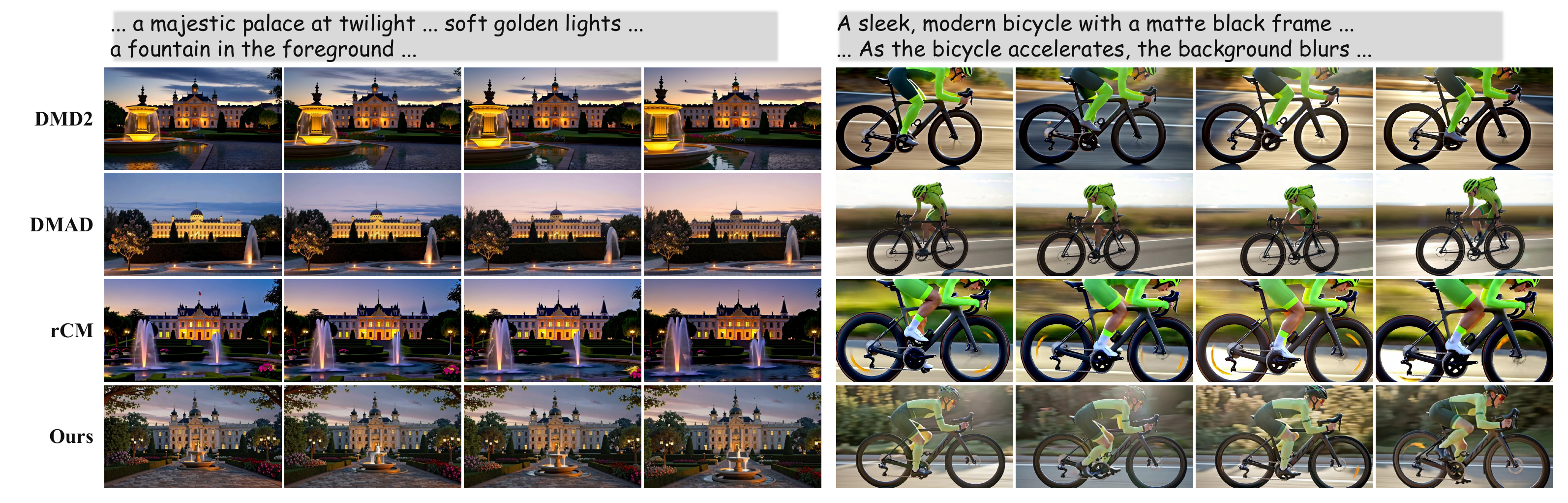}
\caption{
Qualitative comparisons of our method and
baseline models on Wan2.1-T2V-1.3B.
Rows show DMD2, DMAD, rCM, and ours,
in that order.
Within each example, columns show frames
1, 28, 55, and 81, using identical frame
indices across all methods.
All compared videos are generated using
identical initial noise and text prompts.
Prompts are abbreviated for presentation.
}
\label{fig:t2v_qualitative}
\end{figure*}

\paragraph{Text-to-Video Synthesis.}
Our method achieves a VBench total score
of 85.25 and a quality score of 86.28
(Table~\ref{tab:t2v_main}),
outperforming DMD2~\cite{yin2024improved}
(84.38/85.27), DMAD~\cite{yu2026dmad}
(84.65/85.96), and rCM~\cite{zheng2026rcm}
(84.22/85.24) on both metrics.
Qualitative comparisons in Fig.~\ref{fig:t2v_qualitative} presents representative video frames from different methods.
Our results exhibit finer textures and richer scene details (for example, the palace architecture and surrounding vegetation), along with more natural colors and lighting in both scenes, yielding greater visual realism.

\begin{table}[t]
\centering
\caption{
Quantitative comparison of text-to-video generation methods.
All methods use the same resolution and four sampling steps.
The best results are highlighted in bold.
}
\label{tab:t2v_main}
\small
\setlength{\tabcolsep}{3pt}
\renewcommand{\arraystretch}{1.1}
\resizebox{\columnwidth}{!}{
\begin{tabular}{lccccc}
\toprule
Method
& Resolution
& NFE
& Quality $\uparrow$
& Semantic $\uparrow$
& Total $\uparrow$ \\
\midrule

rCM~\cite{zheng2026rcm}
& $832\times480\times81$ & 4
& 85.24 & 80.13 & 84.22 \\

DMAD~\cite{yu2026dmad}
& $832\times480\times81$ & 4
& 85.96 & 79.43 & 84.65 \\

DMD2~\cite{yin2024improved}
& $832\times480\times81$ & 4
& 85.27 & 80.81 & 84.38 \\

\midrule

\textbf{Ours}
& $832\times480\times81$ & 4
& \textbf{86.28}
& \textbf{81.15}
& \textbf{85.25} \\

\bottomrule
\end{tabular}
}
\end{table}

\begin{figure*}[!t]
\centering
\includegraphics[width=\textwidth]{
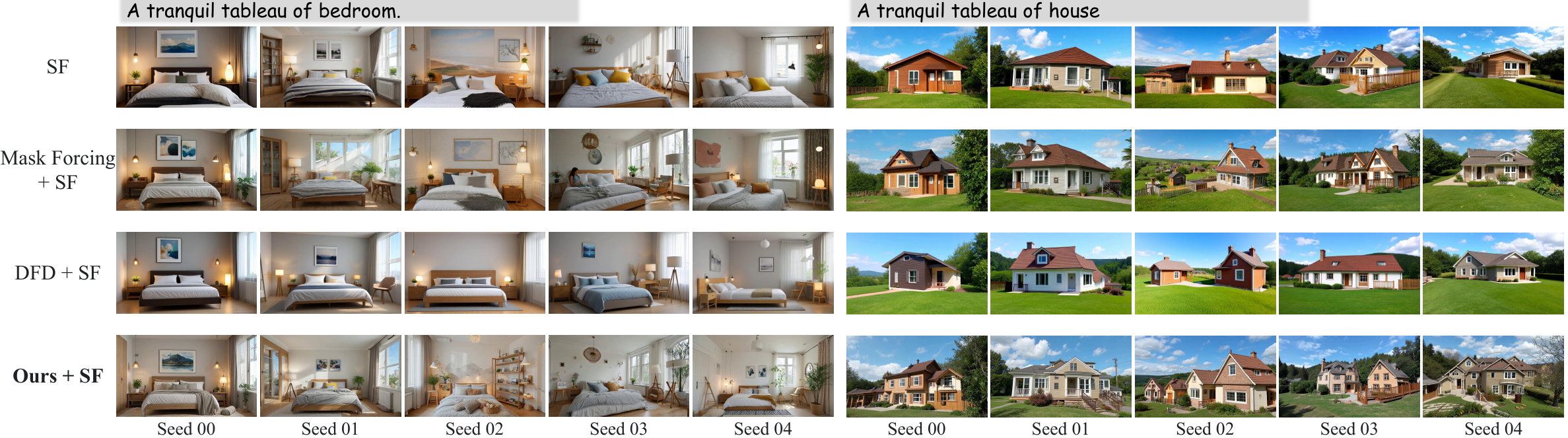}
\caption{
Qualitative comparisons of our method and
baseline models under the Self-Forcing setting
on Wan2.1-T2V-1.3B.
Rows show Self-Forcing, Mask Forcing with
Self-Forcing, Data-Forcing Distillation with
Self-Forcing, and ours, in that order.
Within each example, five samples are generated
using different random seeds.
All compared methods use the same text prompts.
}
\label{fig:sf_diversity}
\end{figure*}

\paragraph{Self-Forcing and Causal-Forcing.}
We further evaluate our method under
Self-Forcing and Causal-Forcing settings.
Under Self-Forcing, our method achieves
a VBench total score of 84.92
(Table~\ref{tab:forcing}), outperforming
Self-Forcing~\cite{huang2025selfforcing}
(84.60), Mask Forcing~\cite{zhao2026maskforcing}
(84.83), and DFD~\cite{chen2026dfd}
(84.07).
Under Causal-Forcing, our method achieves
a total score of 84.78, surpassing
Causal Forcing~\cite{zhu2026causal}
(83.96) and Mask Forcing (84.26). Fig.~\ref{fig:sf_diversity} further illustrates the visual
quality of our method under the Self-Forcing setting. Our results exhibit finer textures and richer scene details, across different random seeds.

\begin{table}[t]
\centering
\caption{
Quantitative comparison under Self-Forcing
and Causal-Forcing settings on VBench using
UltraVideo. Wan2.1-14B is distilled into 1.3B.
All methods use the same resolution and
four sampling steps.
The best results in each setting are highlighted in bold.
}
\label{tab:forcing}
\small
\setlength{\tabcolsep}{3pt}
\renewcommand{\arraystretch}{1.1}
\resizebox{\columnwidth}{!}{
\begin{tabular}{lccccc}
\toprule
Method
& Resolution
& NFE
& Quality $\uparrow$
& Semantic $\uparrow$
& Total $\uparrow$ \\
\midrule

\multicolumn{6}{l}{
\textit{Self-Forcing}
} \\
\midrule

SF~\cite{huang2025selfforcing}
& $832\times480\times81$ & 4
& 85.50 & 81.00 & 84.60 \\

Mask Forcing + SF~\cite{zhao2026maskforcing}
& $832\times480\times81$ & 4
& 85.58 & 81.83 & 84.83 \\

DFD + SF~\cite{chen2026dfd}
& $832\times480\times81$ & 4
& 85.15 & 79.77 & 84.07 \\

\textbf{Ours + SF}
& $832\times480\times81$ & 4
& \textbf{85.65}
& \textbf{82.02}
& \textbf{84.92} \\

\midrule

\multicolumn{6}{l}{
\textit{Causal-Forcing}
} \\
\midrule

CF~\cite{zhu2026causal}
& $832\times480\times81$ & 4
& 84.79 & 80.64 & 83.96 \\

Mask Forcing + CF~\cite{zhao2026maskforcing}
& $832\times480\times81$ & 4
& 85.18 & 80.59 & 84.26 \\

\textbf{Ours + CF}
& $832\times480\times81$ & 4
& \textbf{85.76}
& \textbf{80.83}
& \textbf{84.78} \\

\bottomrule
\end{tabular}
}
\end{table}


\subsection{Ablation Studies}
\label{sec:ablation}

We conduct ablation studies to investigate
the contributions of High-Noise Gating (HNG)
and Noise-Cycle Correction (NCC).
We separately remove each component
and evaluate the resulting models
on text-to-image generation,
text-to-video generation, and
Self-Forcing settings.

\paragraph{Text-to-Image Generation.}
Table~\ref{tab:image_ablation} presents
the ablation results on text-to-image generation.
Removing HNG improves FID from 15.8324
to 14.9881 and CLIP-S from 33.7094
to 33.7700, but degrades PatchFID
from 20.5708 to 21.5822 and ImageReward
from 0.7852 to 0.7100.
Removing NCC degrades all four evaluation
metrics, increasing FID to 17.8100
and PatchFID to 22.0290, while reducing
CLIP-S to 33.5941 and ImageReward to 0.7675.

\begin{table}[t]
\centering
\caption{
Ablation studies on text-to-image generation.
The best results are highlighted in bold.
}
\label{tab:image_ablation}
\small
\setlength{\tabcolsep}{3pt}
\renewcommand{\arraystretch}{1.1}
\resizebox{\columnwidth}{!}{
\begin{tabular}{lcccc}
\toprule
Method
& FID $\downarrow$
& PatchFID $\downarrow$
& CLIP-S $\uparrow$
& ImageReward $\uparrow$ \\
\midrule

Ours
& 15.8324
& \textbf{20.5708}
& 33.7094
& \textbf{0.7852} \\

w/o HNG
& \textbf{14.9881}
& 21.5822
& \textbf{33.7700}
& 0.7100 \\

w/o NCC
& 17.8100
& 22.0290
& 33.5941
& 0.7675 \\

\bottomrule
\end{tabular}
}
\end{table}

\paragraph{Text-to-Video Generation.}
We further evaluate HNG and NCC
under standard text-to-video distillation
and Self-Forcing settings.
The results are presented in
Table~\ref{tab:video_ablation}.

\begin{table}[t]
\centering
\caption{
Ablation studies on video generation under
text-to-video and Self-Forcing settings.
All methods use the same resolution and
four sampling steps.
The best results in each setting are
highlighted in bold.
}
\label{tab:video_ablation}
\small
\setlength{\tabcolsep}{3pt}
\renewcommand{\arraystretch}{1.1}
\resizebox{\columnwidth}{!}{
\begin{tabular}{lccccc}
\toprule
Method
& Resolution
& NFE
& Quality $\uparrow$
& Semantic $\uparrow$
& Total $\uparrow$ \\
\midrule

\multicolumn{6}{l}{
\textit{Text-to-Video (ViPE)}
} \\
\midrule

Ours
& $832\times480\times81$ & 4
& 86.28
& \textbf{81.15}
& \textbf{85.25} \\

w/o HNG
& $832\times480\times81$ & 4
& \textbf{86.48}
& 79.33
& 85.05 \\

w/o NCC
& $832\times480\times81$ & 4
& 86.13
& 80.53
& 85.01 \\

\midrule

\multicolumn{6}{l}{
\textit{Self-Forcing (UltraVideo)}
} \\
\midrule

Ours
& $832\times480\times81$ & 4
& 85.65
& \textbf{82.02}
& 84.92 \\

w/o HNG
& $832\times480\times81$ & 4
& \textbf{86.31}
& 80.97
& \textbf{85.24} \\

w/o NCC
& $832\times480\times81$ & 4
& 85.04
& 80.81
& 84.20 \\

\bottomrule
\end{tabular}
}
\end{table}

\paragraph{Effect of High-Noise Gating.}
Under standard text-to-video distillation,
removing HNG increases the VBench quality
score from 86.28 to 86.48, but decreases
the semantic score from 81.15 to 79.33
and the total score from 85.25 to 85.05.
Under Self-Forcing, removing HNG increases
the quality score from 85.65 to 86.31
and the total score from 84.92 to 85.24,
while reducing the semantic score
from 82.02 to 80.97.
These results indicate that HNG improves
semantic alignment, while its effects
on visual quality and overall performance
vary across settings.

\begin{table}[t]
\centering
\caption{
Ablation study on the number of
Noise-Cycle Correction steps for
text-to-video generation on Wan2.1-T2V-1.3B.
The best results are highlighted in bold.
}
\label{tab:ncc_ablation}
\small
\setlength{\tabcolsep}{3pt}
\renewcommand{\arraystretch}{1.1}
\resizebox{\columnwidth}{!}{
\begin{tabular}{lccccc}
\toprule
Method
& Resolution
& NFE
& Quality $\uparrow$
& Semantic $\uparrow$
& Total $\uparrow$ \\
\midrule

$K=1$
& $832\times480\times81$ & 4
& 85.69 & 80.68 & 84.69 \\

$K=2$
& $832\times480\times81$ & 4
& 86.04 & 81.10 & 85.05 \\

\textbf{$K=4$}
& $832\times480\times81$ & 4
& \textbf{86.28}
& \textbf{81.15}
& \textbf{85.25} \\

$K=6$
& $832\times480\times81$ & 4
& 86.08 & 79.10 & 84.68 \\

\bottomrule
\end{tabular}
}
\end{table}

\paragraph{Effect of Noise-Cycle Correction.}
Removing NCC reduces the VBench quality
score from 86.28 to 86.13, the semantic
score from 81.15 to 80.53, and the total
score from 85.25 to 85.01 under standard
text-to-video distillation.
Similarly, under Self-Forcing,
the quality, semantic, and total scores
decrease from 85.65, 82.02, and 84.92
to 85.04, 80.81, and 84.20, respectively.
These results demonstrate the consistent
contribution of NCC to video generation
performance across both settings.

\paragraph{Effect of Correction Steps.}
We further investigate the effect of the
number of Noise-Cycle Correction (NCC)
steps on text-to-video generation.
Specifically, we vary the correction
steps $K\in\{1,2,4,6\}$ while keeping
the generation sampling steps fixed at four.
The results are presented in
Table~\ref{tab:ncc_ablation}.







\section{Conclusion}
\label{sec:conclusion}

We presented Noise Forcing, a noise-aware framework
that improves teacher supervision by addressing
student--target distribution mismatch.
Noise-Cycle Correction (NCC) refines teacher queries
through re-noising and guided recovery, while
High-Noise Gating (HNG) selectively applies DMD
supervision alongside adversarial training.
Experiments show improvements over DMD2, reducing
image FID from 19.24 to 15.83 and increasing
VBench total score from 84.38 to 85.25.
Additional gains under Self-Forcing and Causal-Forcing
demonstrate its applicability across distillation
settings.
\textbf{Limitation.} NCC increases training overhead,
while HNG relies on predefined noise intervals
that may require adjustment across settings.


\section*{LLM Use Statement}
\label{sec:ai_use}

We used OpenAI ChatGPT to obtain
reviewer-style feedback on the manuscript.
No LLM or AI tools were used for writing and
editing text, preparing related work and citations,
code implementation, experimental design and
analysis, figure preparation, data creation or
annotation, or developing research ideas and
conclusions. The authors take full responsibility
for all submitted content, including the accuracy
of scientific claims, citations, and results.

{
    \small
    \bibliographystyle{ieeenat_fullname}
    \bibliography{main}
}

\clearpage
\onecolumn

\setcounter{page}{1}

\begin{center}
    {\Large\bfseries \thetitle\par}
    \vspace{0.5em}
    {\large Supplementary Material\par}
\end{center}
\vspace{1em}

\appendix

\numberwithin{equation}{section}

\definecolor{nfRed}{RGB}{180,32,38}

\providecommand{\NFChange}[1]{\textcolor{nfRed}{#1}}
\providecommand{\NFEmpty}{\phantom{00.0000}}

\algdef{SE}[NF]{NFIf}{NFEndIf}[1]
  {\textcolor{nfRed}{\algorithmicif\ #1\ \algorithmicthen}}
  {\textcolor{nfRed}{\algorithmicend\ \algorithmicif}}


\newcommand{\NFWideFigure}[3]{%
  \begin{figure*}[t]
    \centering
    \IfFileExists{#1}{%
      \includegraphics[width=0.96\textwidth]{#1}%
    }{%
      \fbox{%
        \parbox[c][0.19\textheight][c]{0.92\textwidth}{%
          \centering
          \textbf{Figure Placeholder}\\[6pt]
          \texttt{\detokenize{#1}}%
        }%
      }%
    }
    \caption{#2}
    \label{#3}
  \end{figure*}%
}

\newcommand{\NFColumnFigure}[3]{%
  \begin{figure}[t]
    \centering
    \IfFileExists{#1}{%
      \includegraphics[width=0.97\columnwidth]{#1}%
    }{%
      \fbox{%
        \parbox[c][0.17\textheight][c]{0.91\columnwidth}{%
          \centering
          \textbf{Figure Placeholder}\\[6pt]
          \texttt{\detokenize{#1}}%
        }%
      }%
    }
    \caption{#2}
    \label{#3}
  \end{figure}%
}


\section{Theoretical Analysis}
\label{app:theory}

We provide additional theoretical derivations for
Noise Forcing and analyze the effects of Noise-Cycle
Correction (NCC) and High-Noise Gating (HNG)
from a gradient-level perspective.

Throughout this section, $t\in(0,1)$ denotes the
continuous rectified-flow noise level, where larger
$t$ corresponds to stronger noise. We omit conditioning
for notational simplicity.

\subsection{Distribution Mismatch and KL Contraction}
\label{app:teacher_error}
\label{app:kl_contraction}

Let $q_t$ and $p_t$ denote the student-induced and
target noisy-state distributions, respectively.
The frozen teacher's clean prediction is denoted by
$\mu_{\mathrm{real}}(u,t)$, while $\mu^\star(u,t)$
denotes the ideal clean predictor for the target
distribution. We define the squared teacher
prediction error as
\begin{equation}
    \ell_t(u)
    =
    \left\|
        \mu_{\mathrm{real}}(u,t)
        -
        \mu^\star(u,t)
    \right\|_2^2.
    \label{eq:app_teacher_error}
\end{equation}

Assume that the teacher error is bounded at a fixed
noise level $t$, such that $0\leq\ell_t(u)\leq M_t$.
For any bounded nonnegative function, the difference
between its expectations under two distributions is
bounded by their total variation distance. Thus,
\begin{equation}
    \mathbb{E}_{u\sim q_t}[\ell_t(u)]
    \leq
    \mathbb{E}_{u\sim p_t}[\ell_t(u)]
    +
    M_t\,\mathrm{TV}(q_t,p_t).
    \label{eq:app_tv_bound}
\end{equation}
Using Pinsker's inequality,
$\mathrm{TV}(q_t,p_t)
\leq \sqrt{\frac{1}{2}D_{\mathrm{KL}}(q_t\|p_t)}$,
we obtain
\begin{equation}
    \mathbb{E}_{q_t}[\ell_t]
    \leq
    \mathbb{E}_{p_t}[\ell_t]
    +
    M_t
    \sqrt{
        \frac{1}{2}
        D_{\mathrm{KL}}(q_t\|p_t)
    }.
    \label{eq:app_pinsker_bound}
\end{equation}
The first term represents the teacher prediction error
on target-distributed noisy states, whereas the second
term captures the additional uncertainty introduced
by student--target distribution mismatch.
This result indicates that a large KL divergence can
loosen the upper bound on teacher prediction error,
even when the teacher performs well on the target
distribution. Importantly, this bound does not imply
a monotonic relationship between the realized teacher
error and KL divergence. Nevertheless, it motivates
reducing the mismatch between student and target
query distributions to improve the reliability
of teacher supervision.

Under the rectified-flow interpolation, a clean
sample $x$ is transformed into a noisy state
$x_t=(1-t)x+t\epsilon$, where
$\epsilon\sim\mathcal{N}(0,I)$.
Consider two noise levels $0<t<s<1$.
We construct a transition from $x_t$ to $x_s$
using a shared Markov kernel.
Define $a=\frac{1-s}{1-t}$ and
\begin{equation}
    x_s
    =
    ax_t+\sqrt{s^2-a^2t^2}\,\xi,
    \qquad
    \xi\sim\mathcal{N}(0,I).
    \label{eq:app_shared_noising}
\end{equation}
Substituting $x_t=(1-t)x+t\epsilon$ gives
\begin{equation}
\begin{aligned}
    x_s
    &=
    a(1-t)x
    +
    at\epsilon
    +
    \sqrt{s^2-a^2t^2}\,\xi
    \\
    &=
    (1-s)x
    +
    at\epsilon
    +
    \sqrt{s^2-a^2t^2}\,\xi.
\end{aligned}
\end{equation}
Since $\epsilon$ and $\xi$ are independent
standard Gaussian variables, their combined
noise variance is
$a^2t^2+(s^2-a^2t^2)=s^2$.
Consequently, $x_s$ follows the rectified-flow
noisy marginal at noise level $s$.

Let $k(x_s\mid x_t)$ denote the shared transition
kernel. The student and target distributions satisfy
$q_s=q_t k$ and $p_s=p_t k$.
By the data-processing inequality for KL divergence,
\begin{equation}
    D_{\mathrm{KL}}(q_s\|p_s)
    \leq
    D_{\mathrm{KL}}(q_t\|p_t).
    \label{eq:app_kl_contraction}
\end{equation}
Therefore, increasing the noise level through a
shared noising kernel cannot increase the KL
divergence between student and target marginals.
This property provides a theoretical motivation
for applying DMD supervision in higher-noise
regions, where the distribution mismatch is
bounded by its value at lower noise levels.
However, KL contraction alone does not guarantee
that teacher prediction error decreases with
noise, since the target-distribution error and
the boundedness constant $M_t$ may also vary
across noise levels.

\subsection{Noise-Cycle Correction and Content Correspondence}
\label{app:ncc_theory}
\label{app:content_correspondence}

Although additional noising contracts the KL
divergence, directly evaluating the teacher at
a higher noise level changes the supervision
location. NCC addresses this issue by combining local
re-noising with teacher-guided transport back
to the original noise level.
Consider a correction round starting from
$x_t$ at noise level $t$.
We first increase the noise to $s>t$,
then apply a teacher-guided reverse update.

Let $F$ be an ideal invertible transport
that maps the target distribution $p_s$
back to $p_t$, such that $F_{\#}p_s=p_t$.
Applying the same transport to the noised
student distribution gives
$\tilde q_t=F_{\#}q_s$.
Because KL divergence is invariant under
a common invertible transformation,
\begin{equation}
\begin{aligned}
    D_{\mathrm{KL}}(\tilde q_t\|p_t)
    &=
    D_{\mathrm{KL}}(q_s\|p_s)
    \\
    &\leq
    D_{\mathrm{KL}}(q_t\|p_t).
\end{aligned}
\label{eq:app_ncc_ideal}
\end{equation}
This idealized result suggests that a
teacher-guided return can preserve the
mismatch reduction obtained through noising,
while restoring the original evaluation
noise level.

In practice, NCC approximates this transport
with a finite-step teacher update.
Given a noise increment
$\delta\sim\mathcal{U}[\delta_{\min},\delta_{\max}]$,
we define $s=t+\delta$, with $s$ clipped below $1$.
The corrected query is constructed as
\begin{equation}
\begin{aligned}
    a&=\frac{1-s}{1-t},\\
    x_s&=
    ax_t+\sqrt{s^2-a^2t^2}\,\xi,\\
    C(x_t,t)
    &=
    x_s-(s-t)v_{\mathrm{real}}(x_s,s).
\end{aligned}
\label{eq:app_ncc_operator}
\end{equation}
After $K$ correction rounds,
$\tilde x_t=C^K(x_t,t)$.
Each round samples a new noise increment
and Gaussian perturbation, while returning
the query to the original noise level $t$.
The theoretical guarantee in
Eq.~\eqref{eq:app_ncc_ideal} assumes an ideal
invertible teacher transport. The practical
NCC implementation uses a learned teacher
and Euler discretization, and therefore does
not necessarily satisfy the same contraction
guarantee.

Reducing the marginal distribution mismatch
does not necessarily imply that the corrected
query preserves the content of the original
student sample. To characterize this distinction,
consider the following decomposition:
\begin{equation}
\begin{aligned}
&
\mu_{\mathrm{real}}(\tilde x_t,t)
-
\mu^\star(x_t,t)
\\
&=
\underbrace{
\mu_{\mathrm{real}}(\tilde x_t,t)
-
\mu^\star(\tilde x_t,t)
}_{\text{Teacher prediction error}}
\\
&\quad+
\underbrace{
\mu^\star(\tilde x_t,t)
-
\mu^\star(x_t,t)
}_{\text{Content correspondence error}}.
\end{aligned}
\label{eq:app_content_decomposition}
\end{equation}
The first term measures the teacher's
prediction error at the corrected query.
The second term represents the difference
between the ideal clean predictions of the
corrected and original queries. While KL
contraction can reduce the upper bound
associated with the first term, it does
not directly control the second term.
This motivates the use of local perturbations
and a limited number of correction rounds
to reduce potential changes to the original
sample content.

Furthermore, the fake-score model remains
trained on the original student distribution
$q_t$. Therefore, Noise Forcing evaluates the
fake-score model at the original state $x_t$,
while evaluating the frozen teacher at the
corrected state $\tilde x_t$.
The resulting DMD direction is
\begin{equation}
    d_t
    \propto
    \mu_{\mathrm{real}}(\tilde x_t,t)
    -
    \mu_{\mathrm{fake}}(x_t,t).
\end{equation}
This design preserves the student-distribution
reference and avoids introducing an additional
fake-score query mismatch.

\subsection{Gradient Analysis of NCC and HNG}
\label{app:teacher_gradient}
\label{app:gan_dmd_gradient}

\NFWideFigure{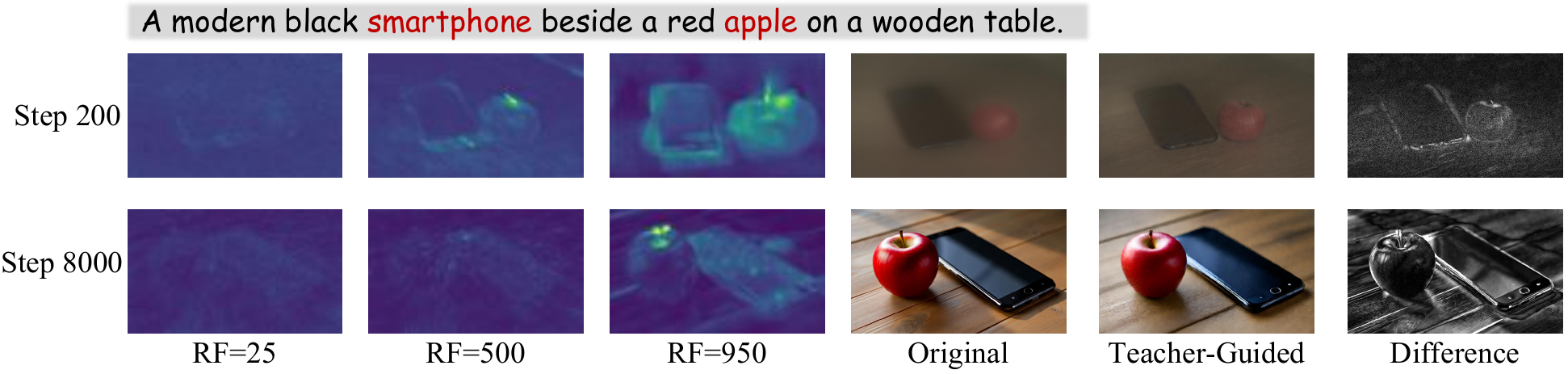}{
Effect of iterative teacher correction on DMD
gradients and generation results.
The first three columns show the RMS differences
between the original and corrected gradients
across rectified-flow noise levels with $K=4$.
The last three columns show the original student
output, the corrected teacher prediction, and
their pixel-wise absolute difference.
}{fig:app_teacher_gradient}

\paragraph{Effect of NCC on DMD Gradients.}
We further analyze the effect of NCC on the
DMD supervision signal from a gradient-level
perspective. Let the student-generated sample
be $x=G_\theta(z)$, and construct the original
student-induced noisy state
$x_t=(1-t)x+t\epsilon$.
For standard DMD~\cite{yin2024onestep},
the unnormalized output-space direction is
$d_t^{\mathrm{base}}
=\mu_{\mathrm{real}}(x_t,t)
-\mu_{\mathrm{fake}}(x_t,t)$.
With NCC, the corresponding direction becomes
$d_t^{\mathrm{NCC}}
=\mu_{\mathrm{real}}(\tilde x_t,t)
-\mu_{\mathrm{fake}}(x_t,t)$.
Their difference is
\begin{equation}
\begin{aligned}
    \Delta d_t
    &=
    d_t^{\mathrm{NCC}}
    -
    d_t^{\mathrm{base}}
    \\
    &=
    \mu_{\mathrm{real}}(\tilde x_t,t)
    -
    \mu_{\mathrm{real}}(x_t,t).
\end{aligned}
\label{eq:app_gradient_difference}
\end{equation}
Thus, with the fake prediction unchanged,
NCC modifies only the teacher component
of the DMD supervision direction.

To further examine its effect on the actual
gradients, we compare the original DMD
gradient $g_0$ with the gradient $g_K$
obtained after $K$ rounds of teacher
correction. We quantify the gradient
difference using the root mean square (RMS):
\begin{equation}
    \mathrm{RMS}(g_K-g_0)
    =
    \sqrt{
        \frac{1}{D}
        \sum_{i=1}^{D}
        (g_{K,i}-g_{0,i})^2
    },
\label{eq:app_gradient_rms}
\end{equation}
where $D$ denotes the number of elements
in the gradient tensor.
This metric measures the magnitude of the
gradient modification introduced by NCC.
A larger RMS value indicates a greater
difference between the original and corrected
gradients, but does not necessarily imply
that the corrected gradient is more accurate.

As shown in Fig.~\ref{fig:app_teacher_gradient},
we examine the effect of iterative teacher
correction on DMD gradients and generation
results with $K=4$. The first three columns
visualize the RMS gradient differences across
rectified-flow noise levels, illustrating how
NCC modifies the supervision signal at different
noise levels. The last three columns show the
original student output, the corrected teacher
prediction, and their pixel-wise absolute
difference, respectively. Combining gradient
differences with visual comparisons provides
both numerical and visual perspectives on
the effect of NCC on teacher supervision.
Importantly, this analysis characterizes
the changes introduced by NCC, rather than
establishing a direct reduction in the
unknown ideal teacher prediction error.

\paragraph{DMD and GAN Gradient Analysis.}
Noise Forcing combines distribution matching
with adversarial supervision. Let
$g_{\mathrm{DMD}}$ and $g_{\mathrm{GAN}}$
denote the DMD and GAN output-space gradients,
respectively:
$g_{\mathrm{DMD}}
=\nabla_x\mathcal L_{\mathrm{NCC}}$
and
$g_{\mathrm{GAN}}
=\nabla_x\mathcal L_{\mathrm{GAN}}$.
With High-Noise Gating, the generator gradient is
\begin{equation}
    \nabla_x\mathcal L_G
    =
    \lambda_{\mathrm{GAN}}g_{\mathrm{GAN}}
    +
    \lambda_{\mathrm{DMD}}m(t)g_{\mathrm{DMD}}.
    \label{eq:app_joint_gradient}
\end{equation}
Here, $m(t)\in\{0,1\}$ denotes a
noise-dependent gating function.
When $m(t)=0$, the DMD contribution is
disabled and the student receives only
adversarial supervision.
When $m(t)=1$, the generator receives both
NCC-based DMD supervision and the
adversarial gradient.

To better understand the characteristics
of these two supervisory signals, we
visualize the spatial distributions of
their gradient magnitudes in the generated
image space. The gradient magnitude at each
spatial location characterizes the strength
of the corresponding output-space supervision
signal. A larger magnitude indicates a
stronger gradient signal at that location.

As shown in Fig.~\ref{fig:app_gan_dmd_gradient},
the first column presents generated images,
while the second and third columns visualize
the corresponding DMD and GAN gradient
magnitudes, respectively. The visualization
uses a color mapping from purple to yellow,
where purple indicates lower gradient intensity
and yellow indicates higher intensity.
By comparing their spatial distributions,
we can examine the intensity patterns of
DMD and GAN supervision across different
image regions and characterize their
distinct effects on generated samples.

This visualization provides an intuitive
perspective on the differences between
DMD and GAN supervision, motivating the
investigation of noise-dependent
supervision strategies. However, gradient
magnitude visualizations alone do not
establish the optimality of the HNG threshold.
The effectiveness of HNG is further evaluated
through quantitative comparisons and
ablation studies.

\NFWideFigure{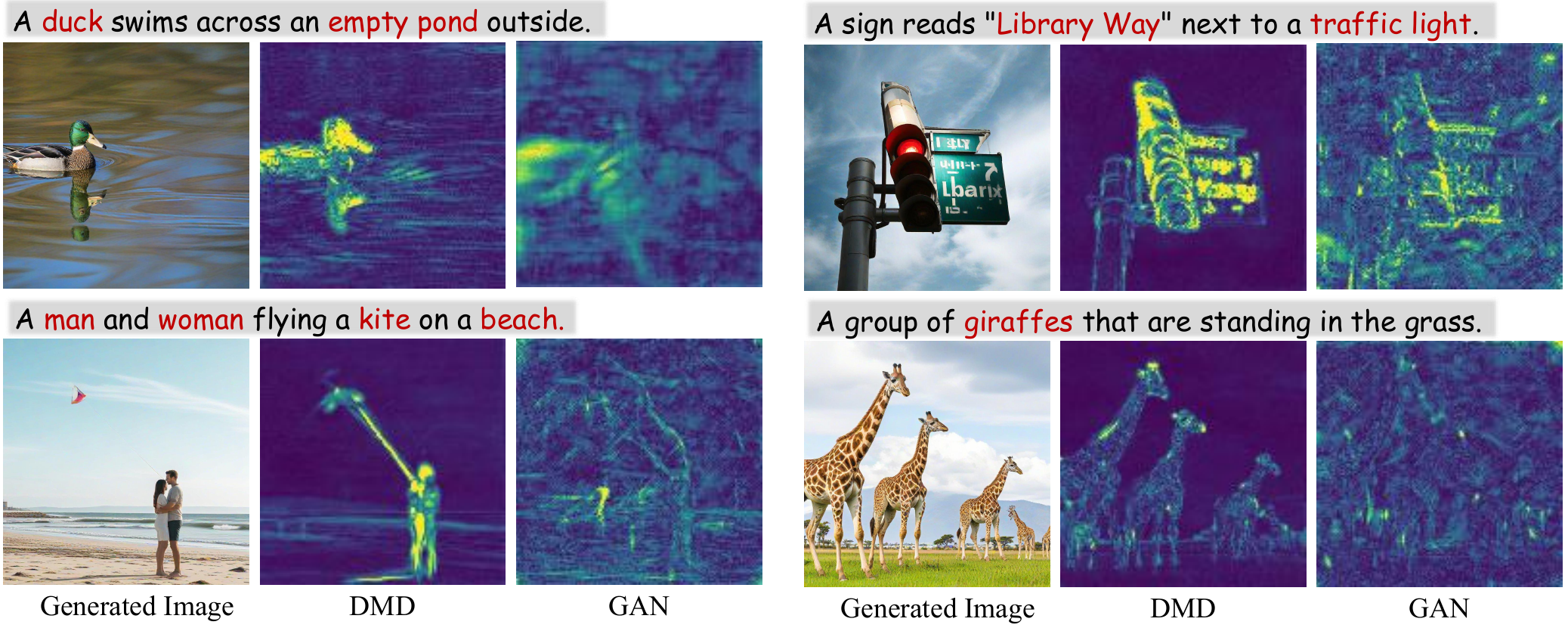}{
Visualization of DMD and GAN gradients.
The first column shows generated images,
while the second and third columns visualize
the corresponding DMD and GAN gradient magnitudes.
Colors from purple to yellow indicate
increasing gradient intensity.
}{fig:app_gan_dmd_gradient}

%
%

\section{Implementation Details and Additional Analyses}
\label{app:implementation}

This section provides the training procedure of
Noise Forcing and additional experimental analyses.
We first present the pseudocode of Noise Forcing
and Noise-Cycle Correction (NCC), using
text-to-image synthesis as an illustrative
configuration. We then complement the NCC
correction-round ablation in the main paper
with text-to-image experiments and analyze
the additional training overhead introduced
by NCC.

\subsection{Training Procedure}
\label{app:training_procedure}

Algorithm~\ref{alg:noise_forcing} summarizes
the overall training procedure of Noise Forcing,
while Algorithm~\ref{alg:ncc} details the
teacher-query correction process.
\NFChange{Red} highlights modifications
to DMD2. We omit conditioning and
minibatch averaging for clarity,
and use $\operatorname{sg}$ to denote
stop-gradient.

Noise Forcing follows the basic DMD2 training
framework, including student sampling,
alternating generator and critic updates,
and the training of the fake-score model
and discriminator.
We introduce NCC to refine teacher queries
and High-Noise Gating (HNG) to selectively
apply DMD supervision according to noise
levels. Adversarial supervision is retained
across all noise levels.

During generator updates, the student first
generates a sample $x=G_\theta(z)$ and
constructs the corresponding noisy state
$x_t$ using the noise scheduler.
When the noise level satisfies the gating
condition $m(t)=1$, NCC performs $K$ rounds
of local re-noising and teacher-guided
recovery to obtain the corrected state
$\tilde{x}_t$.
The frozen teacher is evaluated at
$\tilde{x}_t$, while the fake-score model
is evaluated at the original state $x_t$.
Their prediction difference is normalized
following DMD2~\cite{yin2024improved} and used to construct
the distribution-matching loss.

The overall generator objective is
\begin{equation}
\mathcal{L}_G
=
\lambda_{\mathrm{GAN}}\mathcal{L}_{\mathrm{GAN}}
+
m(t)\lambda_{\mathrm{DMD}}\mathcal{L}_{\mathrm{NCC}},
\label{eq:app_generator_objective}
\end{equation}
where $m(t)\in\{0,1\}$ denotes a
noise-dependent gating function.
The critic update follows DMD2
and is unaffected by NCC and HNG.

For the illustrative text-to-image
configuration, we use $K=4$ NCC correction
rounds and disable DMD supervision at
discrete diffusion timesteps $n<500$,
retaining only adversarial supervision.
At $n\ge500$, both NCC-based DMD and
adversarial supervision are applied.
The NCC perturbation range is set to
$[0.002,0.004]$ in the noise coefficient
space $\sigma_n=\sqrt{1-\bar{\alpha}_n}$.

NCC operates without gradient tracking.
Each correction round independently samples
a noise increment and Gaussian perturbation,
and uses the frozen teacher to recover
the query to its original noise level.
After $K$ correction rounds, an additional
teacher prediction is performed at the
final corrected state.
The re-noising and recovery operations
follow the corresponding noise scheduler.


\begin{figure*}[t]
\centering

\begin{minipage}[t]{0.485\textwidth}
\vspace{0pt}


\begin{algorithm}[H]
\caption{Noise Forcing Training}
\label{alg:noise_forcing}
\footnotesize
\begin{algorithmic}[1]

\Require Models
$G_\theta,\mu_{\mathrm{real}},
\mu_{\mathrm{fake}},D$;
real data $\mathcal D$.

\Require
\NFChange{Noise gate $m(t)$ and NCC parameters.}

\State
\NFChange{Use an increased adversarial weight
$\lambda_{\mathrm{GAN}}$.}

\Statex
\NFChange{\textbf{T2I example:}
$K=4$,
$m(n)=\mathbf{1}\{n\ge500\}$.}

\For{each training iteration}

    \If{a generator update is scheduled}

        \State Sample
        $z,\epsilon\sim\mathcal N(0,I)$
        and $t\sim p(t)$.

        \State $x\gets G_\theta(z)$

        \State
        $x_t\gets
        \operatorname{sg}(
        \Call{Noisify}{x,\epsilon,t})$

        \State
        $\mathcal L_G\gets
        \lambda_{\mathrm{GAN}}
        \mathcal L_{\mathrm{GAN}}(x;D)$

        \NFIf{$m(t)=1$}

            \State
            \NFChange{
            $\tilde x_t\gets$
            \Call{NCC}{$x_t,t$}
            }

            \State
            \NFChange{
            $r\gets
            \operatorname{sg}(
            \mu_{\mathrm{real}}(\tilde x_t,t))$
            }

            \State
            $f\gets
            \operatorname{sg}(
            \mu_{\mathrm{fake}}(x_t,t))$

            \State
            $d\gets
            \operatorname{sg}\!\left(
            \operatorname{DMD2Norm}(r-f;x,r)
            \right)$

            \State
            $\mathcal L_{\mathrm{NCC}}
            \gets
            \tfrac12
            \|x-\operatorname{sg}(x+d)\|^2$

            \State
            $\mathcal L_G\gets
            \mathcal L_G+
            \lambda_{\mathrm{DMD}}
            \mathcal L_{\mathrm{NCC}}$

        \NFEndIf

        \State Update $\theta$ using
        $\nabla_\theta\mathcal L_G$.

    \EndIf

    \State Apply the DMD2 critic update.

\EndFor

\end{algorithmic}
\end{algorithm}

\end{minipage}
\hfill
\begin{minipage}[t]{0.485\textwidth}
\vspace{0pt}


\begin{algorithm}[H]
\caption{Noise-Cycle Correction (NCC)}
\label{alg:ncc}
\footnotesize

\begingroup

\begin{algorithmic}[1]

\Require Query $x_t$, noise level $t$,
frozen teacher $\mu_{\mathrm{real}}$.

\Require Correction rounds $K$;
perturbation sampler $p_\delta$.

\Statex
\textbf{T2I example:}
$K=4$,
$\delta_\sigma\sim
\mathcal U[0.002,0.004]$.

\Statex
$\sigma_n=\sqrt{1-\bar{\alpha}_n}$.

\State
$\tilde x_t\gets\operatorname{sg}(x_t)$

\For{$k=1,\ldots,K$}

    \State Sample
    $\delta\sim p_\delta$,
    $\xi\sim\mathcal N(0,I)$.

    \State
    $s\gets
    \Call{IncreaseNoiseLevel}{t,\delta}$

    \State
    $x_s\gets
    \Call{ReNoise}{\tilde x_t,t,s,\xi}$

    \State
    $\tilde x_t\gets
    \Call{TeacherRecover}{
    x_s,s,t,\mu_{\mathrm{real}}}$

\EndFor

\State
\Return $\operatorname{sg}(\tilde x_t)$

\end{algorithmic}
\endgroup

\end{algorithm}

\end{minipage}

\end{figure*}

\subsection{Additional Ablation on NCC Correction Rounds}
\label{app:ncc_steps}

In Sec.~4.3 of the main paper, we investigate
the effect of NCC correction rounds on
text-to-video generation.
To further examine whether the observed
behavior generalizes across generation
tasks, we provide additional ablation
results on text-to-image synthesis.

Specifically, we vary the number of
correction rounds
$K\in\{1,2,4,6\}$ while keeping
the student sampling steps fixed at four.
Following DMD2, we distill SDXL into
a four-step generator using 500K real
images from LAION-Aesthetics and their
corresponding teacher-generated samples.
We conduct zero-shot evaluation on
COCO 2014. The results are presented
in Table~\ref{tab:app_t2i_k}.

As shown in Table~\ref{tab:app_t2i_k},
$K=4$ achieves the best FID, PatchFID,
and ImageReward scores of 15.83, 20.57,
and 0.7852, respectively.
Although $K=2$ achieves a slightly higher
CLIP-S, its performance on the remaining
metrics is inferior to that of $K=4$.
Further increasing the correction count
to $K=6$ degrades performance across
all four metrics compared with $K=4$,
indicating that additional correction
rounds do not necessarily lead to
continuous performance improvements.

These observations are consistent with
the overall trend of the text-to-video
ablation in the main paper:
moderate correction improves generation
performance, whereas excessive correction
may reduce its effectiveness.
Considering the results across generation
tasks, we adopt $K=4$ as the default
number of NCC correction rounds.


\begin{table}[H]
\centering

\begin{minipage}[t]{0.49\linewidth}
\vspace{0pt}
\centering

\caption{
Additional ablation on NCC correction
rounds for text-to-image generation.
All methods use four inference steps.
The best results are highlighted in bold.
}
\label{tab:app_t2i_k}

\small
\setlength{\tabcolsep}{3pt}
\renewcommand{\arraystretch}{1.1}

\resizebox{\linewidth}{!}{%
\begin{tabular}{lcccc}
\toprule
Rounds
& FID $\downarrow$
& PatchFID $\downarrow$
& CLIP-S $\uparrow$
& ImageReward $\uparrow$ \\
\midrule
$K=1$
& 17.3124 & 22.6518 & 33.7314 & 0.7538 \\
$K=2$
& 16.2257 & 23.6320 & \textbf{33.7703} & 0.7221 \\
$K=4$
& \textbf{15.8324} & \textbf{20.5708}
& 33.7094 & \textbf{0.7852} \\
$K=6$
& 16.3859 & 22.5334 & 33.6309 & 0.6950 \\
\bottomrule
\end{tabular}%
}

\end{minipage}%
\hfill%
\begin{minipage}[t]{0.49\linewidth}
\vspace{0pt}
\centering

\caption{
Relative training time with different
NCC correction rounds.
$K=0$ denotes training without NCC.
All configurations retain the same HNG settings.
Lower values indicate higher training efficiency.
}
\label{tab:app_overhead}

\small
\setlength{\tabcolsep}{4pt}
\renewcommand{\arraystretch}{1.12}

\resizebox{\linewidth}{!}{%
\begin{tabular}{lccccc}
\toprule
Setting & $K=0$ & $K=1$ & $K=2$ & $K=4$ & $K=6$ \\
\midrule
T2I 
& \textbf{1.000}
& 1.099 & 1.124 & 1.136 & 1.149 \\
T2V 
& \textbf{1.000}
& 1.107 & 1.134 & 1.144 & 1.161 \\
\bottomrule
\end{tabular}%
}

\end{minipage}

\end{table}


\subsection{Training-Time Overhead}
\label{app:training_cost}

NCC introduces additional teacher evaluations
during generator training. For each active NCC
update, the method performs $K$ teacher-guided
correction rounds followed by one final teacher
prediction. Relative to the configuration without
NCC but with the same HNG gating function $m(t)$,
the additional number of teacher evaluations is
\begin{equation}
\Delta N_{\mathrm{teacher}}(t)
=
K\,m(t).
\label{eq:app_teacher_overhead}
\end{equation}

We further measure the effect of different NCC
correction counts on training efficiency under
text-to-image and text-to-video settings.
T2I and T2V experiments are conducted on
NVIDIA RTX 5090 and RTX PRO 6000 GPUs,
respectively. All configurations use the same
HNG settings and differ only in the number
of NCC correction rounds $K$.
We convert the measured training-speed ratios
into relative training times for the same
amount of training work, normalized by the
$K=0$ configuration without NCC.
The results are presented in
Table~\ref{tab:app_overhead}.

As shown in Table~\ref{tab:app_overhead},
the relative training time increases
with the number of NCC correction rounds.
With the default $K=4$ configuration,
the relative training times for T2I and
T2V are 1.136 and 1.144, corresponding
to approximately 13.6\% and 14.4\%
additional training-time overhead,
respectively. These results indicate that
NCC introduces moderate training costs
while leaving the student inference
procedure unchanged. All distilled models
retain four-step inference.
\section{Additional Qualitative Comparisons}
\label{app:qualitative}

We provide additional qualitative comparisons
across text-to-image (T2I), text-to-video (T2V),
Self-Forcing (SF), and Causal-Forcing (CF) settings.
For T2I, we compare
Decoupled DMD~\cite{liu2026decoupleddmd},
DMAD~\cite{yu2026dmad},
DMD2~\cite{yin2024improved},
and Noise Forcing.
For T2V, we compare DMD2,
DMAD, rCM~\cite{zheng2026rcm}, and Noise Forcing.
The SF comparisons include
Self-Forcing~\cite{huang2025selfforcing},
Mask Forcing~\cite{zhao2026maskforcing} + SF,
DFD~\cite{chen2026dfd} + SF,
and Noise Forcing + SF,
while the CF comparisons include
Causal-Forcing~\cite{zhu2026causal},
Mask Forcing + CF, and Noise Forcing + CF.

All compared methods use identical text prompts
and matched random seeds within each example.
For video comparisons, we extract frames
1, 28, 55, and 81 (one-based indexing),
corresponding to approximately 0.00, 1.69,
3.38, and 5.00 seconds at 16 fps.
Identical frame indices are used across methods
to ensure consistent temporal comparisons.
The complete video prompts are provided
alongside their corresponding figures.

\begin{figure}[H]
\centering
\includegraphics[width=0.90\linewidth]{
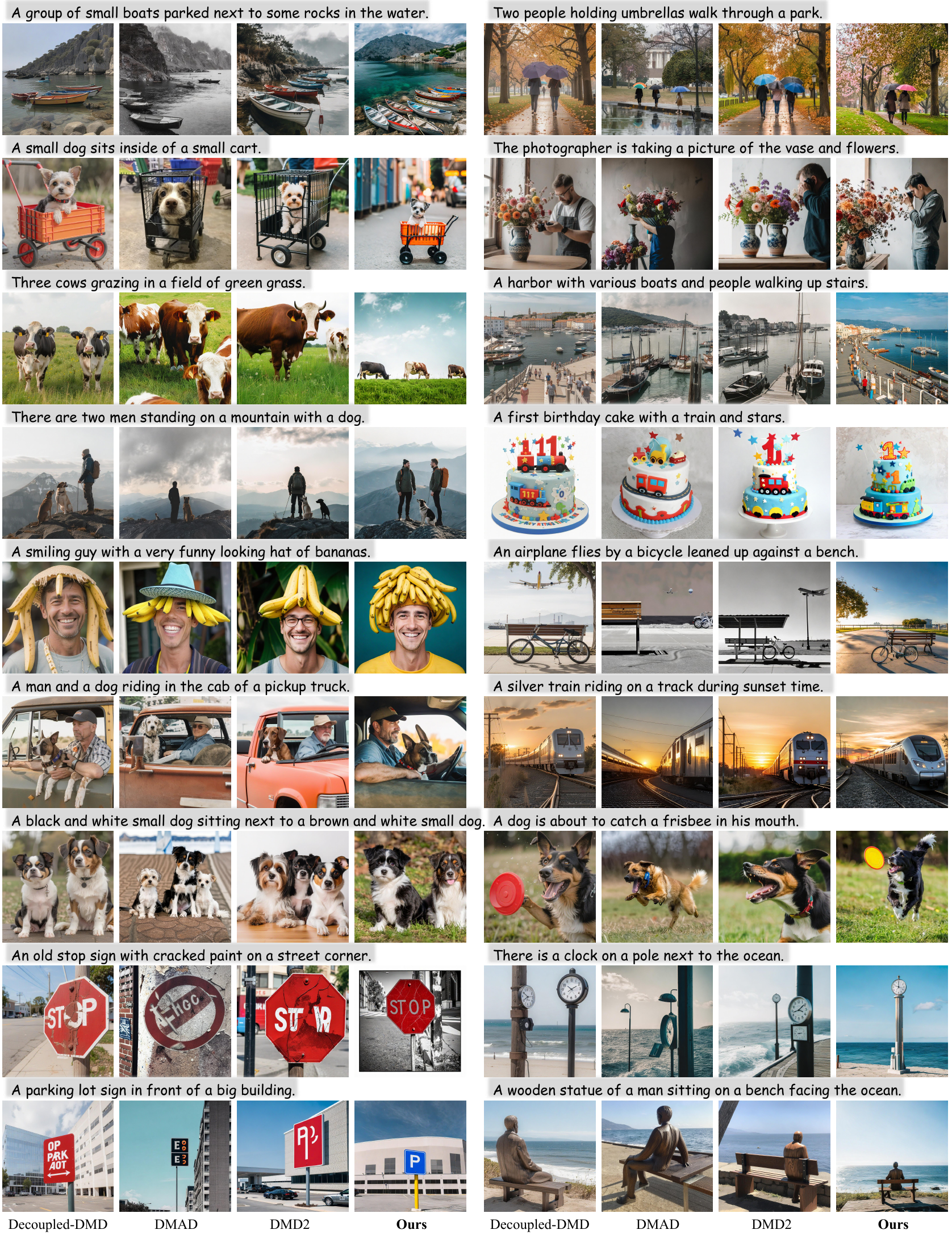}
\caption{
Additional qualitative comparisons for text-to-image generation.
Within each example, columns show Decoupled DMD, DMAD, DMD2, and
Noise Forcing (ours), respectively. Compared methods use the same
text prompt and matched random seeds.
}
\label{fig:app_t2i_visual}
\end{figure}

\paragraph{Case-by-Case Analysis.}
\textbf{Image Generation.}
As shown in Fig.~\ref{fig:app_t2i_visual},
Noise Forcing demonstrates improved semantic alignment
across several challenging examples.
In the mountain scene with two men and a dog,
only our method correctly generates the specified
entities and their counts.
This highlights its ability to follow compositional
prompts involving multiple entities without
omitting or duplicating objects.
In the grazing cows example, our method accurately
depicts three cows grazing in a green field.
Unlike some competing methods that depict cows
standing or facing the camera, our method better
captures the grazing behavior specified in the prompt.
In the stop sign example, competing methods produce
incomplete or distorted text, whereas our method
renders the complete word ``STOP''.
The clearly defined letters also improve the
readability and visual authenticity of the sign.
Similarly, our method correctly renders a recognizable
``P'' symbol in the parking sign example.
For the first birthday cake, our method accurately
captures fine-grained semantic elements, including
the numeral ``1'', the train, and the stars.
These elements are coherently integrated into the
cake design, maintaining both semantic accuracy
and visual coherence.
These examples illustrate improved object counting,
text rendering, and fine-grained semantic alignment.

\textbf{Video Generation.}
Across text-to-video, Self-Forcing, and Causal-Forcing
settings, Noise Forcing exhibits improved semantic
alignment and visual fidelity, with more natural colors,
balanced illumination, and richer visual details.

\begin{figure}[H]
\centering

\begin{minipage}{\linewidth}
\noindent\textbf{Prompt 1.}
A majestic sea turtle glides gracefully through the crystal-clear waters of a vibrant coral reef, its patterned shell catching the sunlight filtering through the surface. The turtle's flippers move in a rhythmic, almost dance-like motion, propelling it effortlessly past schools of colorful fish and swaying sea anemones. As it swims deeper, the hues of the ocean shift from bright turquoise to a serene, deeper blue, revealing the intricate beauty of the underwater world. The turtle pauses momentarily near a cluster of coral, its wise eyes taking in the surroundings before continuing its tranquil journey through the vast, mesmerizing ocean.
\end{minipage}

\vspace{0.5em}

\includegraphics[width=0.72\linewidth]{
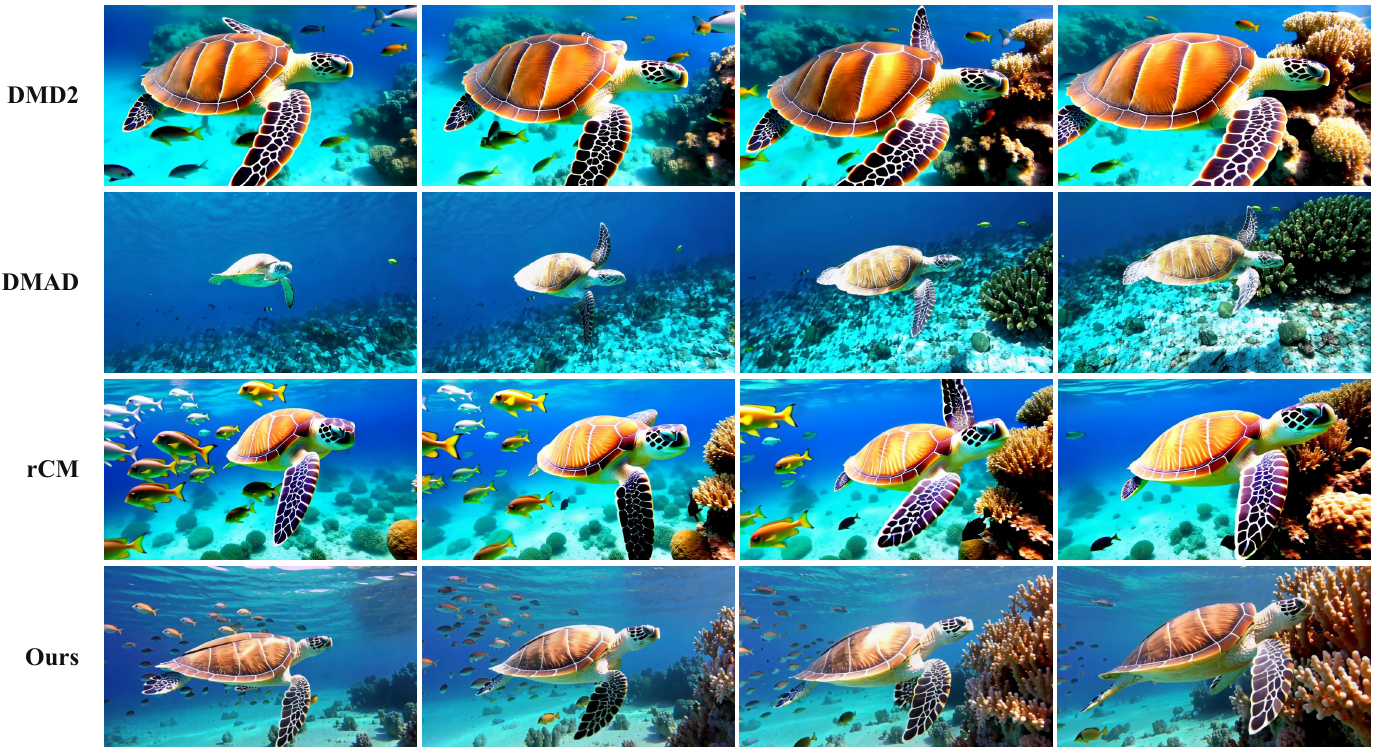}

\caption{
Qualitative comparison of text-to-video generation
for Prompt 1.
Rows show DMD2, DMAD, rCM, and Noise Forcing (ours).
Columns show four frames extracted at identical
temporal indices across methods.
}
\label{fig:app_t2v_1}

\end{figure}

\begin{figure}[H]
\centering

\begin{minipage}{\linewidth}
\noindent\textbf{Prompt 3.}
A stylish umbrella with a wooden handle and a vibrant, floral-patterned canopy rests elegantly against a vintage leather handbag on a quaint cobblestone street. The handbag, crafted from rich, brown leather with intricate stitching and brass buckles, exudes timeless charm. As the scene transitions, raindrops begin to fall, creating a gentle patter on the umbrella's canopy, while the handbag remains poised and untouched. The final shot captures the umbrella open, providing shelter, with the handbag nestled safely beneath, both items radiating a sense of classic elegance and practicality amidst the soft, rainy ambiance.
\end{minipage}

\vspace{0.5em}

\includegraphics[width=0.77\linewidth]{
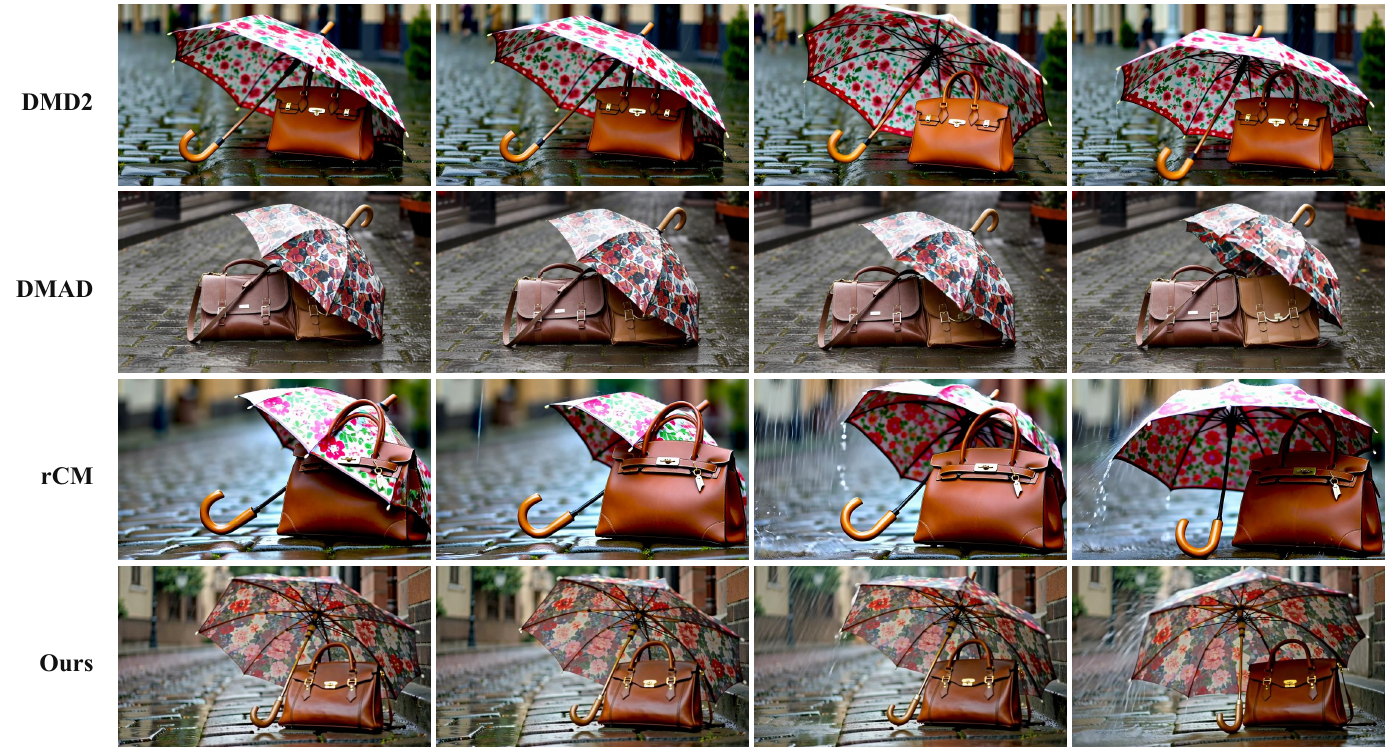}

\caption{
Qualitative comparison of text-to-video generation
for Prompt 3.
Rows show DMD2, DMAD, rCM, and Noise Forcing (ours).
Columns show four frames extracted at identical
temporal indices across methods.
}
\label{fig:app_t2v_4}

\end{figure}

For the sea turtle example (Fig.~\ref{fig:app_t2v_1}),
DMD2 and rCM exhibit excessive color saturation,
particularly in the turtle shell and surrounding water.
In contrast, Noise Forcing produces more natural
underwater lighting and color transitions while
preserving shell textures, flipper patterns,
and surrounding marine life.
Similar improvements are observed in the umbrella
and handbag example (Fig.~\ref{fig:app_t2v_4}),
where our method faithfully reproduces floral patterns,
leather textures, metal buckles, and cobblestone details,
while capturing the onset of rainfall and maintaining
consistent spatial relationships.
The subtle variations in surface textures and
reflections further contribute to the realism
of the rainy scene.
Notably, DMAD generates an additional handbag,
whereas our method preserves the intended object count.

\begin{figure}[H]
\centering

\begin{minipage}{\linewidth}
\noindent\textbf{Prompt 1.}
A sleek, futuristic robot with gleaming silver and blue accents performs intricate dance moves in the heart of Times Square. The robot's movements are fluid and precise, capturing the attention of onlookers amidst the vibrant, neon-lit billboards and bustling crowds. As it spins and twirls, its LED eyes flash in sync with the pulsating electronic music. The camera zooms in to reveal the robot's detailed mechanics and expressive gestures, highlighting its advanced design. The scene transitions to a wide shot, showcasing the iconic Times Square backdrop, with the robot's dance creating a mesmerizing spectacle in the lively urban setting.
\end{minipage}

\vspace{0.5em}

\includegraphics[width=0.69\linewidth]{
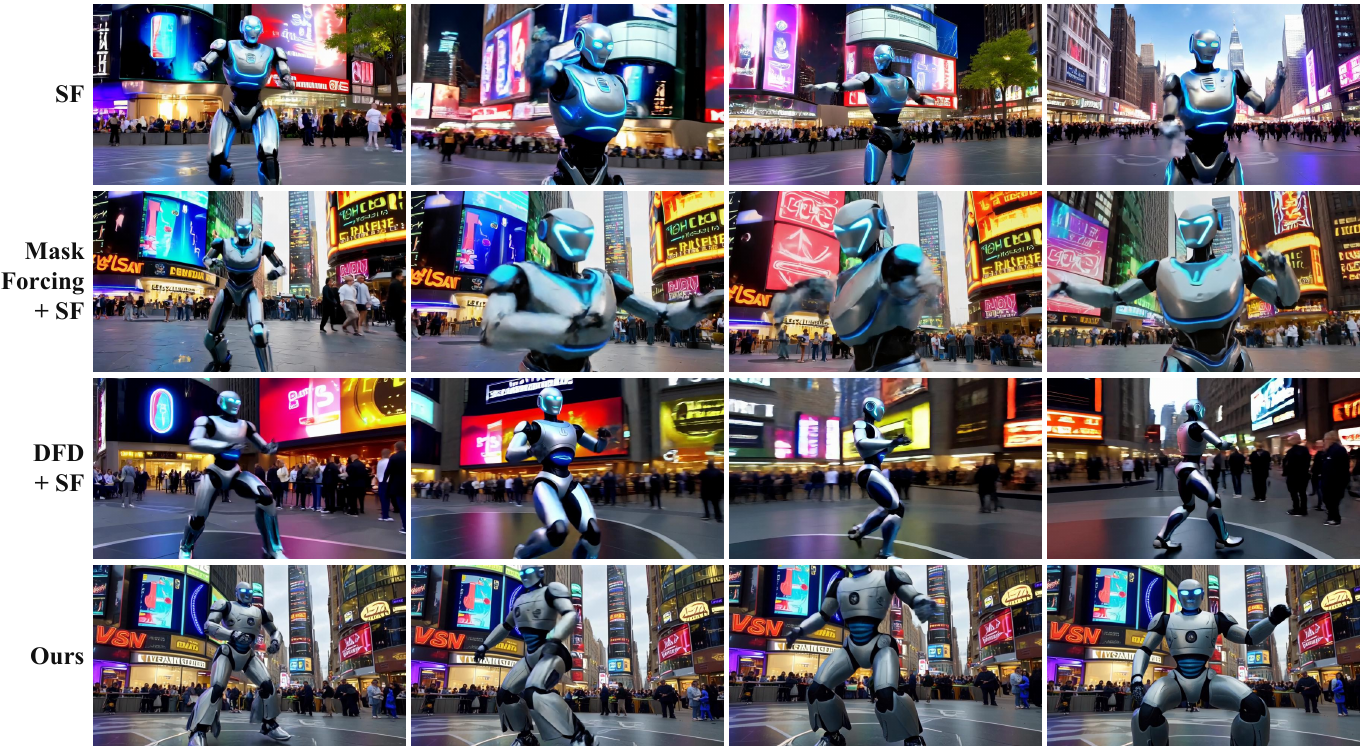}

\caption{
Qualitative comparison under the Self-Forcing
setting for Prompt 1.
Rows show Self-Forcing, Mask Forcing + SF,
DFD + SF, and Noise Forcing + SF (ours).
Columns show four frames extracted at identical
temporal indices across methods.
}
\label{fig:app_sf_1}

\end{figure}

\begin{figure}[H]
\centering

\begin{minipage}{\linewidth}
\noindent\textbf{Prompt 2.}
The camera begins with a sweeping view of the iconic Bund in Shanghai, capturing the historic waterfront promenade. As it pans left, the majestic colonial-era buildings come into focus, their intricate architectural details illuminated by the soft glow of streetlights. The bustling Huangpu River flows alongside, with boats and ferries creating gentle ripples on the water's surface. The skyline gradually reveals the modern skyscrapers of Pudong across the river, their glass facades reflecting the twilight hues. The scene transitions to the lively promenade, where locals and tourists alike stroll, capturing the essence of Shanghai's blend of old-world charm and contemporary vibrancy.
\end{minipage}

\vspace{0.5em}

\includegraphics[width=0.69\linewidth]{
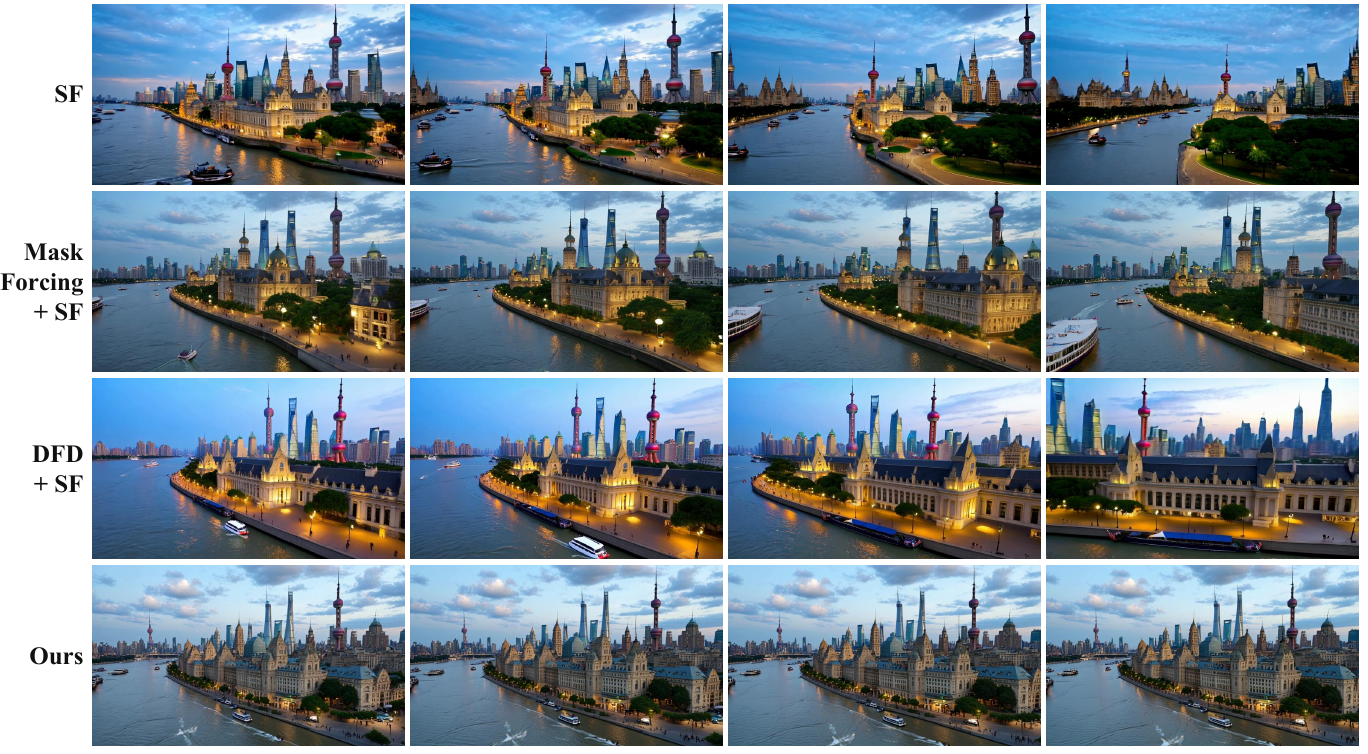}

\caption{
Qualitative comparison under the Self-Forcing
setting for Prompt 2.
Rows show Self-Forcing, Mask Forcing + SF,
DFD + SF, and Noise Forcing + SF (ours).
Columns show four frames extracted at identical
temporal indices across methods.
}
\label{fig:app_sf_2}

\end{figure}

The benefits of Noise Forcing are also evident
in the Self-Forcing comparisons.
The dancing robot (Fig.~\ref{fig:app_sf_1}) exhibits
well-defined mechanical structures, realistic metallic
textures, and more balanced scene illumination.
Likewise, in the Shanghai Bund example
(Fig.~\ref{fig:app_sf_2}), our method preserves
architectural details while producing more natural
building colors, water reflections, and sky tones,
avoiding the excessive saturation observed in
some competing methods.

\begin{figure}[H]
\centering

\begin{minipage}{\linewidth}
\noindent\textbf{Prompt 1.}
A playful tabby cat with bright green eyes dashes across a sunlit meadow, its fur gleaming in the golden light. The cat's tail is held high, and its paws barely touch the ground as it sprints with joyous abandon. The scene shifts to a close-up of the cat's face, capturing its wide-eyed excitement and twitching whiskers. Next, the cat leaps over a small stream, its body arched gracefully in mid-air. Finally, it lands softly on the other side, pausing momentarily to look back with a satisfied expression, the vibrant meadow and clear blue sky providing a picturesque backdrop.
\end{minipage}

\vspace{0.5em}

\includegraphics[width=0.95\linewidth]{
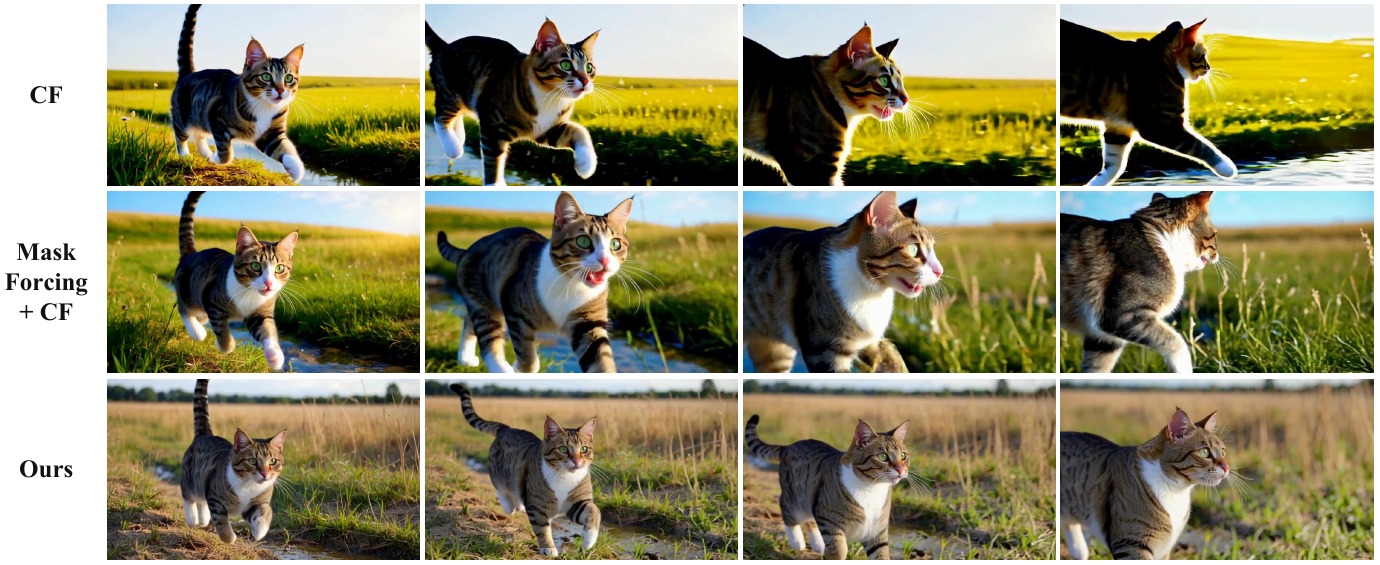}

\caption{
Qualitative comparison under the Causal-Forcing
setting for Prompt 1.
Rows show Causal-Forcing, Mask Forcing + CF,
and Noise Forcing + CF (ours).
Columns show four frames extracted at identical
temporal indices across methods.
}
\label{fig:app_cf_1}

\end{figure}

The running tabby cat generated under Causal-Forcing
(Fig.~\ref{fig:app_cf_1}) provides another example
of improved visual realism.
Compared with the baselines, our method exhibits
more balanced illumination, softer contrast,
natural meadow colors, and detailed fur textures,
while maintaining a relatively consistent subject
appearance across the displayed frames.
The natural shading and preservation of subtle
fur patterns further enhance the photographic
realism of the generated frames.

\subsection{Text-to-Image Results}
\label{app:t2i_qualitative}

\subsection{Text-to-Video Results}
\label{app:t2v_qualitative}


\begin{figure}[H]
\centering

\begin{minipage}{\linewidth}
\noindent\textbf{Prompt 2.}
A charming red barn, painted in a warm, inviting hue, stands serenely in the middle of a lush, green meadow. The barn's rustic wooden structure contrasts beautifully with the vibrant wildflowers that dot the landscape. In the background, rolling hills and a clear blue sky create a picturesque setting, with fluffy white clouds lazily drifting by. The scene is bathed in the soft, golden light of late afternoon, casting gentle shadows and enhancing the tranquil atmosphere. Birds can be seen fluttering around, adding a touch of life to this idyllic countryside tableau.
\end{minipage}

\vspace{0.5em}

\includegraphics[width=0.72\linewidth]{
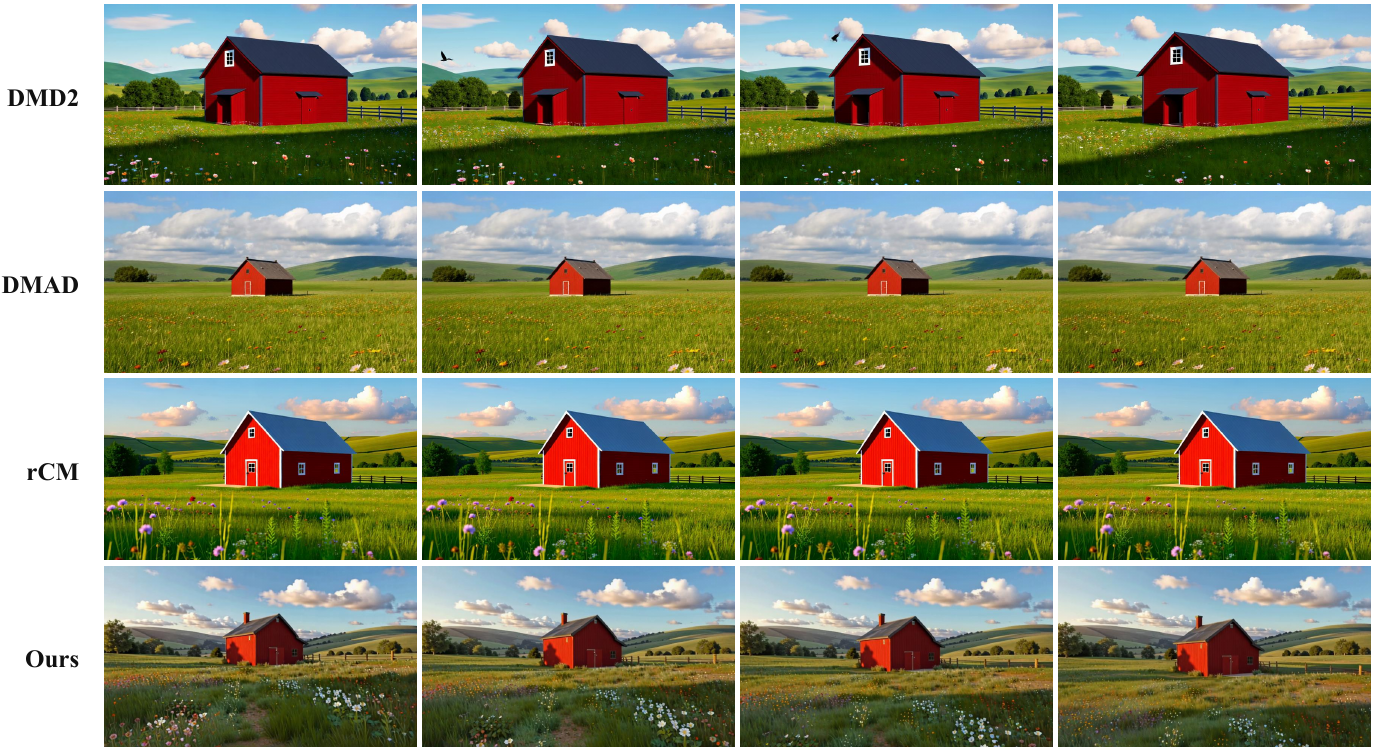}

\caption{
Qualitative comparison of text-to-video generation
for Prompt 2.
Rows show DMD2, DMAD, rCM, and Noise Forcing (ours).
Columns show four frames extracted at identical
temporal indices across methods.
}
\label{fig:app_t2v_3}

\end{figure}


\begin{figure}[H]
\centering

\begin{minipage}{\linewidth}
\noindent\textbf{Prompt 4.}
A majestic stone archway stands tall in a lush, verdant forest, its ancient structure covered in moss and ivy, hinting at centuries of history. Sunlight filters through the dense canopy above, casting dappled light and shadows on the arch's weathered surface. Birds flit through the air, their songs adding a serene soundtrack to the scene. As the camera moves closer, intricate carvings on the arch become visible, depicting mythical creatures and ancient symbols. The atmosphere is one of mystery and tranquility, inviting viewers to imagine the stories and secrets held within this timeless gateway.
\end{minipage}

\vspace{0.5em}

\includegraphics[width=0.77\linewidth]{
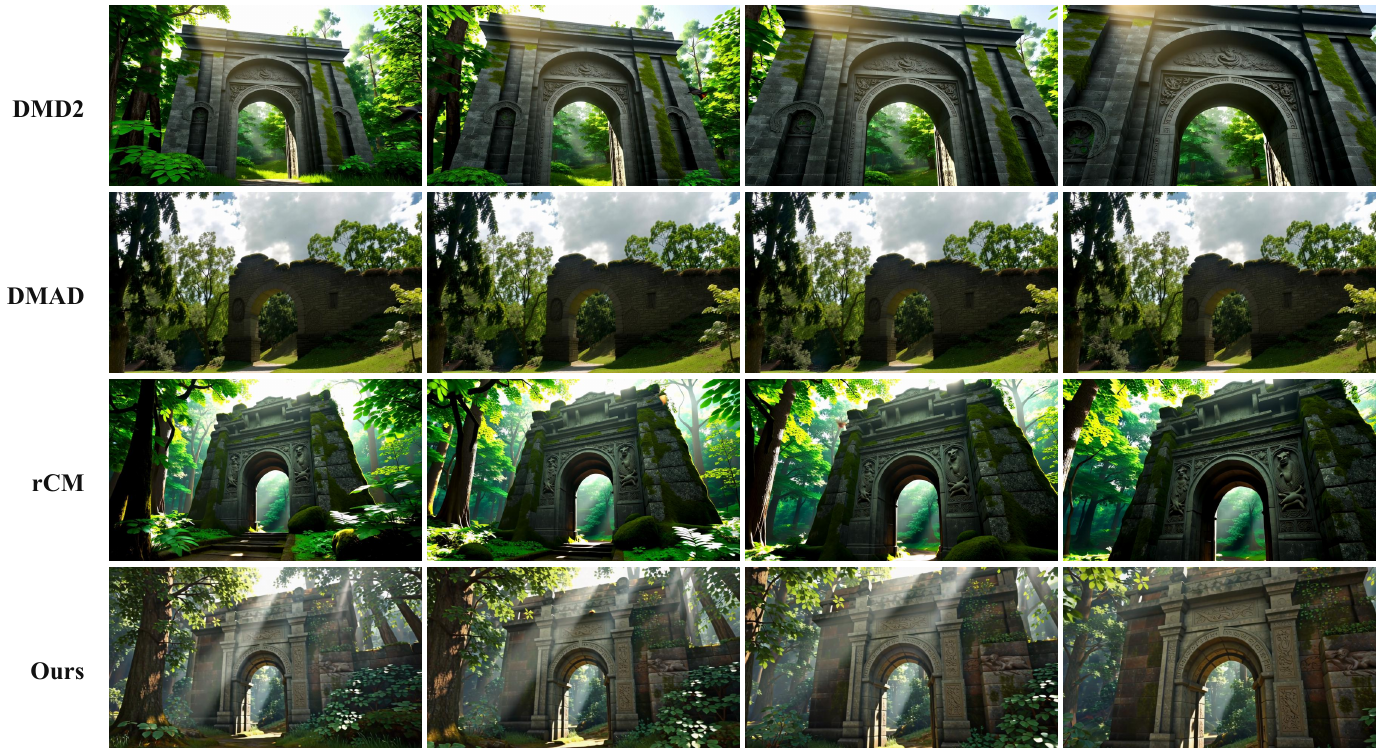}

\caption{
Qualitative comparison of text-to-video generation
for Prompt 4.
Rows show DMD2, DMAD, rCM, and Noise Forcing (ours).
Columns show four frames extracted at identical
temporal indices across methods.
}
\label{fig:app_t2v_5}

\end{figure}

\subsection{Self-Forcing Results}
\label{app:sf_qualitative}

\subsection{Causal-Forcing Results}
\label{app:cf_qualitative}


\begin{figure}[H]
\centering

\begin{minipage}{\linewidth}
\noindent\textbf{Prompt 2.}
Gwen Stacy, in her iconic Spider-Gwen suit with a white hood and pink accents, sits cross-legged on a rooftop under a twilight sky, engrossed in a thick, leather-bound book. The cityscape behind her is bathed in the soft glow of streetlights and the distant hum of traffic. Her expressive eyes, framed by her mask, move intently across the pages, occasionally glancing up as if lost in thought. The animated style captures the fluidity of her movements, from the gentle flipping of pages to the subtle shifts in her posture. The scene transitions to a close-up of her face, revealing a serene smile as she finds solace in the story, with the vibrant colors and dynamic lines of the animation bringing her character to life.
\end{minipage}

\vspace{0.5em}

\includegraphics[width=0.95\linewidth]{
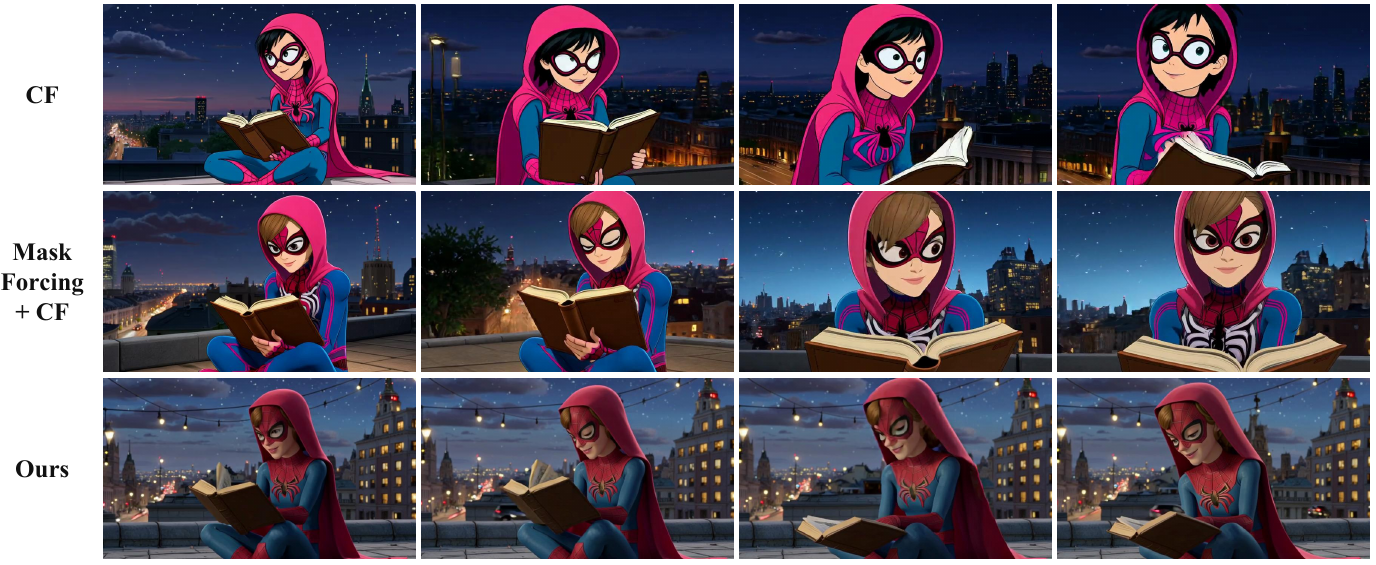}

\caption{
Qualitative comparison under the Causal-Forcing
setting for Prompt 2.
Rows show Causal-Forcing, Mask Forcing + CF,
and Noise Forcing + CF (ours).
Columns show four frames extracted at identical
temporal indices across methods.
}
\label{fig:app_cf_2}

\end{figure}









\begin{figure}[H]
\centering

\begin{minipage}{\linewidth}
\noindent\textbf{Prompt 3.}
In a sunlit meadow, a golden retriever with a shiny coat playfully bounds around a majestic chestnut horse, whose mane flows gracefully in the breeze. The dog, wearing a red bandana, barks joyfully as it circles the horse, which stands calmly, its eyes reflecting gentle curiosity. The scene shifts to the dog and horse standing side by side, the dog sitting attentively while the horse lowers its head, nuzzling the dog affectionately. The final shot captures them walking together along a dirt path, the dog trotting happily beside the horse, their companionship evident against the backdrop of rolling green hills and a clear blue sky.
\end{minipage}

\vspace{0.5em}

\includegraphics[width=0.95\linewidth]{
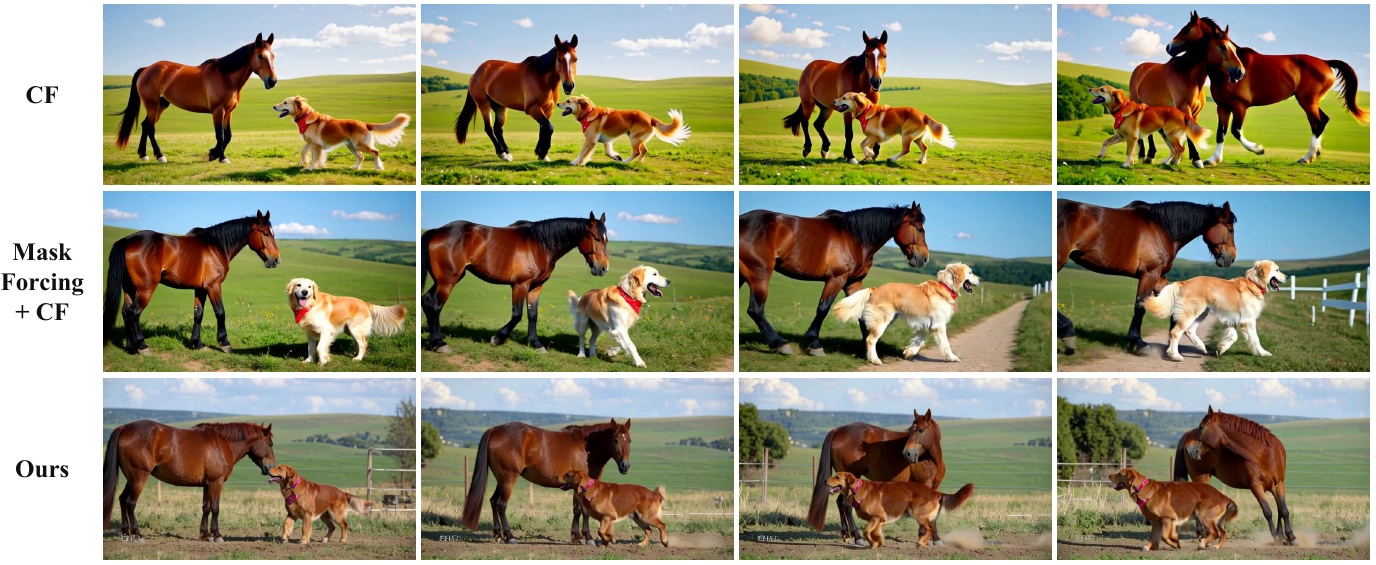}

\caption{
Qualitative comparison under the Causal-Forcing
setting for Prompt 3.
Rows show Causal-Forcing, Mask Forcing + CF,
and Noise Forcing + CF (ours).
Columns show four frames extracted at identical
temporal indices across methods.
}
\label{fig:app_cf_4}

\end{figure}








\end{document}